%% file: main.tex
\documentclass[11pt,a4paper]{article}
\usepackage[T1]{fontenc}
\usepackage{lmodern}
\usepackage[margin=25mm]{geometry}
\usepackage{microtype}
\usepackage[authoryear,round]{natbib}
\setcitestyle{citesep={;},aysep={,},yysep={;}}
\input{math_commands.tex}

\usepackage{booktabs,nicefrac,tabularx,mathtools,amssymb,amsthm}
\usepackage[dvipsnames]{xcolor}
\usepackage{graphicx}
\usepackage{algorithm,algpseudocode}
\usepackage{tikz-cd,tikz,subfigure,placeins}
\usetikzlibrary{automata,positioning,arrows.meta}
\usepackage[hidelinks]{hyperref}

\definecolor{darkred}{rgb}{0.55,0,0}
\definecolor{darkblue}{rgb}{0,0,0.55}

\newtheorem{theorem}{Theorem}
\newtheorem{lemma}{Lemma}
\newtheorem{proposition}{Proposition}
\newtheorem{corollary}{Corollary}
\newtheorem{definition}{Definition}

\newtheorem{remark}{Remark}

\newcommand{\Fcat}{\mathcal{F}_{\mathrm{cat}}}
\newcommand{\Fpart}{\mathcal{F}_{\mathrm{part}}}

\title{Distributional Reinforcement Learning via Bellman-Closed Statistics}
\author{%
  Juliet Bringas Miranda\textsuperscript{1,2}\qquad
  Aur\'elien Garivier\textsuperscript{1}\qquad
  Olivier Capp\'e\textsuperscript{2}\\[0.65em]
  \small\textsuperscript{1}École normale supérieure de Lyon\\
  \small\textsuperscript{2}École normale supérieure, Paris%
}
\date{}
\hypersetup{pdftitle={Distributional Reinforcement Learning via Bellman-Closed Statistics},pdfauthor={Juliet Bringas Miranda, Aurélien Garivier, Olivier Cappé}}

\begin{document}
\maketitle

\begin{abstract}

We present a distributional reinforcement learning (DistRL) framework based on
Bellman-closed moments, which propagates return distribution approximations without any
intermediate projection step. With a known model, matching $m$ exact
moments gives a Wasserstein-1 ($W_1$) error bound of order $\Delta_\nu/m$,
where $\Delta_\nu$ bounds the return support diameter. A three-state
example shows that midpoint-quantile dynamic programming incurs an
additional effective-horizon factor in the worst case, up to saturation
at the support diameter. We further show that, with Maximum-Entropy
reconstruction, a small number of moments already suffices to recover accurate
return distributions, with guarantees in Kullback--Leibler divergence. For
distributional policy evaluation with access to a simulator, we derive a minimax
finite-sample $W_1$ guarantee by controlling a weighted discrepancy between
estimated and true Chebyshev moments. Finally, we combine the moment
representation and Maximum-Entropy reconstruction in a new deep RL algorithm. Experiments on six DeepMind Control Suite tasks show that, with only 4~moments, it matches the performance of standard distributional baselines.

\end{abstract}

\section{Introduction}

Distributional Reinforcement Learning (DistRL) extends classical
reinforcement learning by modeling the full distribution of the return rather
than only its expectation \citep{Bellemare2017Distributional}. Besides
providing access to risk-sensitive criteria, distributional methods have shown
strong empirical performance even when the objective remains expected return
maximization \citep{dabney2018qr,dabney2018implicit,nguyen2021distributional,yang2019fully}. 

A fundamental difficulty is that return distributions are
infinite-dimensional objects and must therefore be represented approximately.
Classical approaches
in this field represent the return distribution with fixed-size discrete representations that
are not preserved by the distributional Bellman operator. After each update, it is
necessary to \emph{project} the resulting distribution onto the chosen representation set ~\citep{bdr2023}.
Repeated projections can introduce errors that accumulate during policy evaluation or planning.

Alternatively, we consider representing the return distribution through
statistics that are preserved by Bellman updates, which, as \cite{Rowland2019StatisticsSamples} show, must be polynomial moments
of the return in the infinite-horizon discounted setting. We show in this paper that moment-based representations are particularly suited in settings
where a concise distributional representation is needed. Large
representations can be memory-intensive in multivariate-reward
\citep{freirich2019bellmangan} and multi-agent settings
\citep{sun2023factorizing}, while large action spaces, such as
language-model vocabularies, also pose scalability challenges for
value-based DistRL \citep{pmlr-v306-zhou26z}. A central question is therefore whether a small number of moments retains enough distributional information
for accurate reconstruction and effective learning. We develop this approach in three stages---exact dynamic programming,
estimation from a simulator, and deep RL---each corresponding to
our three contributions.

In Section~\ref{sec:moment-matching}, we formulate distributional dynamic programming (DDP) as a
moment-matching problem: the first $m$ polynomial moments are
propagated through their exact Bellman recursion without intermediate
projection, and the return distribution is reconstructed only afterward.
Section~\ref{sec:w1-reconstruction} gives the $O(\Delta_\nu/m)$ $W_1$ bound
for exact moment matching and establishes the worst-case error rate of
midpoint-quantile dynamic programming. At equal budgets, the latter
incurs an additional factor of $1/(1-\gamma)$ before the error saturates
at the support diameter. To select a distribution that matches the
computed moments, we use the maximum entropy criterion. For Maximum Entropy reconstruction,
we derive KL guarantees under regularity assumptions and demonstrate
accurate tabular reconstructions with small moment budgets.

Without access to the exact MDP model, we study in Section \ref{sec:finite-sample} the estimation of the return moments assuming access to a simulator of the environment. We provide finite sample guarantees in a weighted Chebyshev moment discrepancy suited to distribution recovery.  The analysis
identifies this discrepancy with a Cram\'er-type metric
contracted by the normalized Bellman operator. This allows us to derive a minimax sample complexity bound in $W_1$ for any reconstruction that matches the estimated moments.

Finally, in Section~\ref{sec:maxent-dqn} we extend our framework to model-free deep RL with MaxEnt-DQN,
which parameterizes return distributions in the MaxEnt exponential
family and computes sampled Bellman targets through the moment
recursion, without explicit distributional projection.
The critic minimizes the same weighted Chebyshev moment discrepancy
analyzed in Section~\ref{sec:finite-sample}. Experiments reported in Section~\ref{sec:dmc-control} show that on six DeepMind Control Suite tasks, MaxEnt-DQN remains competitive
with standard distributional baselines using only four moments.

\section{Preliminaries}
\label{sec:drl}

We consider a discounted Markov Decision Process (MDP)  $(\mathcal X,\mathcal A,p,\rho,\gamma)$
with finite state and action spaces, $\gamma\in[0,1)$, and bounded rewards. For simplicity, we assume that,
conditionally on $(X_t,A_t)$, the reward
$R_t\sim\rho(X_t,A_t)$ and the next state
$X_{t+1}\sim p(\cdot\mid X_t,A_t)$ are independent.
For a stationary deterministic policy $\pi$, the \emph{return} is
$
Z^\pi=\sum_{t\ge0}\gamma^tR_t,
$
and we denote by $\nu^\pi(x,a)$ its law conditional on
$(X_0,A_0)=(x,a)$. We write $\Delta_\nu$ for a uniform bound on the
support length of $\nu^\pi(x,a)$.

\paragraph{Distributional Bellman equation.}Fix a policy $\pi$. For a family of
distributions $\nu=(\nu(x,a))_{(x,a)\in\mathcal X\times\mathcal A}$, the distributional Bellman operator is defined by 

\begin{equation}
\label{eq:dist-bellman}
  \small{(\mathcal T^\pi\nu)(x,a)
  :=
  \rho(x,a)*D_\gamma
  \left(
    \sum_{x'\in\mathcal X}
    p(x'\mid x,a)\,
    \nu(x',\pi(x'))
  \right),}
\end{equation}
where $*$ denotes convolution and $D_\gamma$ is the
pushforward by $z\mapsto\gamma z$. The true return-law family satisfies the fixed-point relation
$\nu^\pi=\mathcal T^\pi\nu^\pi$. The iterates $
  \nu_{k+1}=\mathcal T^\pi\nu_k
$ describe the ideal distributional dynamic programming algorithm that converges to the exact return  law \citep{bdr2023}. A main challenge of DistRL is that general return distributions cannot be represented exactly, so 
practical DDP methods instead restrict the iterates to a
finite-dimensional family of distributions $\mathcal F$ and apply
\begin{equation}
\label{eq:general-drl}
\widehat\nu_{k+1}^\pi(x,a)
=
\bigl(
\Pi_{\mathcal F}\mathcal T^\pi\widehat\nu_k^\pi
\bigr)(x,a),
\end{equation}
where $\Pi_{\mathcal F}$ maps distributions back to $\mathcal F$.
Representative choices of $\mathcal F$ and $\Pi_{\mathcal F}$ are reviewed in
Section~\ref{sec:related}. Among them, quantile distributional RL
\citep[QDRL;][]{dabney2018qr} takes for $\mathcal F$ the uniform mixtures of $N$
Dirac masses.

\paragraph{Representing distributions by statistics.}
An alternative view, introduced by \cite{Rowland2019StatisticsSamples},
is to describe a DistRL algorithm through the statistics of the return
distribution that it represents. Consider a finite family of statistics $s_{1:m}:=(s_1,...,s_m)$. 
To perform the Bellman iteration directly in this
representation, we must compute the next statistics
$s_{1:m}(\mathcal T^\pi\nu_k)$ from the current statistics
$s_{1:m}(\nu_k)$.
A collection of statistics that permits this exact update
for every input family $\nu_k$ is called \emph{Bellman closed}.
Without this property, statistical functional dynamic
programming (SFDP) first imputes a distribution
$\psi(\widehat S_k)$ consistent with the current statistics
and then applies the Bellman operator:
\begin{equation}
\label{eq:sfdp}
  \widehat S_{k+1}
  =
  s_{1:m}\bigl(\mathcal T^\pi\psi(\widehat S_k)\bigr).
\end{equation}
The composition $\psi\circ s_{1:m}$ plays the role of
$\Pi_{\mathcal F}$ in \eqref{eq:general-drl}, introducing
approximation inside the Bellman loop \citep{bdr2023}.

\paragraph{Bellman-closed moments.} Our method falls in the SFDP framework. We represent each return law by its first $m$ polynomial moments,
\[
  S^\pi(x,a)
  :=
  \bigl(s_i(\nu^\pi(x,a))\bigr)_{i=1}^{m},
  \qquad
  s_i(\nu):=\int z^i\,d\nu(z),
\]
with the convention $S_0\equiv1$.
Polynomial moments are Bellman closed and, up to a change
of basis, are the only finite Bellman-closed families of
statistics \citep{Rowland2019StatisticsSamples}. Their recursion follows directly from the random-variable
form of \eqref{eq:dist-bellman}:
\begin{equation}\label{eq:drl-rv}
    Z^\pi(x,a)\overset{d}{=}R+\gamma Z^\pi(X',\pi(X'))
\end{equation}

where $R\sim\rho(x,a)$, $X'\sim p(\cdot\mid x,a)$.
Expanding powers of \eqref{eq:drl-rv} by the binomial formula  defines the \emph{moment Bellman operator} $
  B^\pi_{(m)}:
  \mathbb R^{\mathcal X\times\mathcal A\times m}
  \longrightarrow
  \mathbb R^{\mathcal X\times\mathcal A\times m},
$
whose coordinates, for $i=1,\ldots,m$, are
\begin{equation}\label{eq:moment-operator}
  \bigl(B^\pi_{(m)}S\bigr)_i(x,a) = \sum_{j=0}^{i}
  \binom{i}{j}\gamma^{\,i-j}
  \E\!\left[R^j\mid x,a\right]
  \E\!\left[
    S_{i-j}\bigl(X',\pi(X')\bigr)
    \mid x,a
  \right].
\end{equation}
Concretely, if $S$ contains the first $m$ moments of a distribution family $\nu$, then
$B^\pi_{(m)}S$ contains those of $\mathcal T^\pi\nu$.
In particular the true moment vector of the return law is the fixed point of this operator, $S^\pi=B^\pi_{(m)}S^\pi$.
Thus the moment update is exact and requires no intermediate
distributional imputation or projection.

\section{Projection-Free Moment DDP}
\label{sec:moment-matching}
Having identified power moments as the Bellman-closed representation
that avoids intermediate reconstruction, we now develop our
projection-free DDP method. For a known MDP, we use \eqref{eq:moment-operator} to
compute return moments in two settings: evaluation of a
given policy and control under the expected-return criterion.
Both use the iteration
\begin{equation}
\label{eq:moment-iterates}
  S^{(k+1)}=B^{\pi_k}_{(m)}S^{(k)},
\end{equation}
with different choices of $\pi_k$.
A return distribution is reconstructed only after the
moments have been computed.

\paragraph{Moment policy evaluation.}
For a fixed stationary deterministic policy $\pi$, take
$\pi_k\equiv\pi$. Then $S^\pi$ is the unique fixed point
of $B^\pi_{(m)}$, and \eqref{eq:moment-iterates} converges
to $S^\pi$ from any initial condition
\citep[Proposition~8.7]{bdr2023}.

\paragraph{Moment value iteration.}
For control, an optimal policy maximizes expected discounted
return from every state. Write $
  Q^\pi(x,a):=S_1^\pi(x,a),
  \qquad
  Q^\star(x,a):=\max_\pi Q^\pi(x,a).
$
An optimal policy $\pi^\star$ is characterized by
$\pi^\star(x)\in\argmax_{a\in\mathcal A}Q^\star(x,a)$
for every state $x$. Moment value iteration chooses $\pi_k$ in \eqref{eq:moment-iterates} as a current greedy policy,
\[
  \pi_k(x)\in
  \argmax_{a\in\mathcal A}S_1^{(k)}(x,a),
\]

Taking $i=1$ in \eqref{eq:moment-operator} gives the ordinary optimality bellman equation thus the first moment follows ordinary value iteration
and converges to $Q^\star$. The following result is proved in Appendix \ref{app:control}. 

\begin{proposition}[Moment value iteration]
\label{prop:moment-vi}
Assume that the expected-return-optimal policy $\pi^\star$
is unique. Then, for every initial condition $S^{(0)}$,
the iterates \eqref{eq:moment-iterates} with
$\pi_k(x)\in\argmax_{a\in\mathcal A}S_1^{(k)}(x,a)$
satisfy
\[
  S^{(k)}\longrightarrow S^{\pi^\star},
\]
and $\pi_k=\pi^\star$ for all sufficiently large $k$.
\end{proposition}

Without uniqueness, the first moment still converges to
$Q^\star$, but distinct optimal policies may have different
higher moments. Switching between them can therefore
prevent convergence of the full moment vector as the following proposition shows. The proof can be found  in Appendix~\ref{app:control-nonunique}.
\begin{proposition}[Failure under non-unique optimal policies]\label{prop:fail}
Let $0<\gamma<1$ and $m\ge2$. If the optimal policy is not unique, the moment value
iterates~\eqref{eq:moment-iterates} may fail to converge, in either of two senses:
\begin{enumerate}\setlength\itemsep{2pt}
\item[(i)] there is a finite MDP and a greedy selection rule $g$ for
which $\bigl(S^{(k)}\bigr)$ fails to converge from \emph{every} initial
condition $S^{(0)}$;
\item[(ii)] there is a finite MDP and an initial condition $S^{(0)}$ for
which $\bigl(S^{(k)}\bigr)$ fails to converge for \emph{every} greedy
selection rule.
\end{enumerate}
\end{proposition}
This parallels the behavior of the distributional Bellman
optimality operator \citep{Bellemare2017Distributional,bdr2023}.

\subsection{Wasserstein reconstruction error}
\label{sec:w1-reconstruction}

We compare the $W_1$ reconstruction error of exact moment matching with
that of midpoint-quantile dynamic programming for a fixed policy.

\paragraph{Reconstruction from exact moments.}
Recovering a distribution from finitely many moments is the classical
truncated moment problem \citep{Akhiezer1965Moment}. If $\nu_0$ and
$\widehat\nu_0$ are probability measures on $[a,b]$ that share their first
$m$ polynomial moments, then
\begin{equation}\label{eq:generic w1 bound}
  W_1\bigl(\nu_0,\widehat\nu_0\bigr)\leq\frac{6(b-a)}{m}.
\end{equation}
This follows from \citet[Proposition~1]{kongvaliant2017}. For
completeness, Appendix~\ref{app:proof_W1_from_moments} gives a proof
with the explicit constant. Thus, if $\widehat\nu^\pi(x,a)$ matches the
first $m$ moments of $\nu^\pi(x,a)$ and is supported on the same return
interval, then
\begin{equation}\label{eq: moment matching error}
  \sup_{(x,a)\in\mathcal X\times\mathcal A}
  W_1\bigl(\widehat\nu^\pi(x,a),\nu^\pi(x,a)\bigr)
  \leq\frac{6\Delta_\nu}{m}.
\end{equation}

\paragraph{Error accumulation under repeated projection.}
Let $\Pi_N$ place equal mass at the $N$ quantile levels $(2i-1)/(2N)$,
$i=1,\ldots,N$, and let $\widehat\nu_N^\pi$ denote the fixed point of
$\Pi_N\mathcal T^\pi$ \citep{dabney2018qr,bdr2023}. The usual QDRL
bound scales as $1/[N(1-\gamma)]$
\citep[Lemma~5.30]{bdr2023}. Using the state-action return intervals
defined by the essential support endpoints of $\nu^\pi$, we obtain
\begin{equation}\label{eq:qdrl-error}
  \sup_{(x,a)\in\mathcal X\times\mathcal A}
  W_1\bigl(\widehat\nu_N^\pi(x,a),\nu^\pi(x,a)\bigr)
  \leq \Delta_\nu\min\!\left\{1,\frac{1}{2N(1-\gamma)}\right\}.
\end{equation}
Indeed, both the Bellman operator and quantile projection preserve these
intervals. Bellman invariance follows from the endpoint recursions in
Proposition~\ref{prop:support_endpoints}, and applying the projected
operator from $\nu^\pi$ shows that its fixed point lies in the same
intervals. This gives the bound $\Delta_\nu$. For a law supported on
$[a,b]$, the single-projection error is at most $(b-a)/(2N)$.
On each quantile cell of mass $1/N$, the integral of the deviation from
the midpoint quantile is at most $1/(2N)$ times the quantile span of that
cell. The spans sum to at most $b-a$. Applying this estimate to
$\mathcal T^\pi\widehat\nu_N^\pi$ and using the $\gamma$-contraction of
$\mathcal T^\pi$ in the supremum $W_1$ metric gives the second bound.

\begin{proposition}[Worst-case error of midpoint-quantile dynamic programming]
\label{prop:qdrl-lower}
For every $N\geq1$, there is a three-state MDP with rewards in
$[0,1]$ and a single action per state whose rewards and transitions
are independent of $\gamma$. For every $0<\gamma<1$, its maximum return
support diameter is $\Delta_\nu=\gamma$, and its $N$-quantile fixed point
satisfies
\begin{equation}\label{eq:qdrl-lower}
  \sup_x W_1\bigl(\widehat\nu_N^\pi(x),\nu^\pi(x)\bigr)
  = \frac{\Delta_\nu}{4N(1-\gamma)+\gamma}
  \geq \frac{\Delta_\nu}{5}
        \min\!\left\{1,\frac{1}{N(1-\gamma)}\right\}.
\end{equation}
\end{proposition}

\begin{proof}
A waiting state $x$ gives reward $0$ and moves to $g$ with probability
$q=1/(4N)$, otherwise returning to $x$. State $g$ gives reward $1$ and
moves to an absorbing zero-reward state $z$. The return from $x$ is
$\gamma^\tau$, where $\tau\geq1$ is the first hitting time of $g$.
Its support has diameter $\gamma$, and the other returns are deterministic.
At the candidate quantile fixed point $(\delta_0,\delta_1,\delta_0)$
on $(x,g,z)$, the Bellman target at $x$ is
$(1-q)\delta_0+q\delta_\gamma$. All midpoint quantiles are zero because
$q<1/(2N)$, and the targets at $g$ and $z$ are already Dirac measures.
This verifies the fixed point. Its error at $x$ is the mean of the
nonnegative true return. The mean satisfies
$v(x)=\gamma[(1-q)v(x)+q]$, so it equals
$\gamma q/(1-\gamma+\gamma q)$. This gives the equality and the lower
bound in \eqref{eq:qdrl-lower}.
\end{proof}

A single finite MDP also suffices for a prescribed range
$1\leq N\leq N_{\max}$. Add waiting states $x_j$ with exit probabilities
$2^{-(j+2)}$ for $0\leq j\leq\lfloor\log_2N_{\max}\rfloor$, sharing $g$
and $z$. At budget $N$, the state with $j=\lfloor\log_2N\rfloor$ has
exit probability in $[1/(4N),1/(2N))$ and gives the same lower bound.

Equations \ref{eq:qdrl-error} and \ref{eq:qdrl-lower} determine the
worst-case order of the QDRL error up to constants. At equal budgets
$m=N$ and while $N(1-\gamma)\geq1$, QDRL incurs an extra worst-case
factor of $1/(1-\gamma)$ relative to the moment-matching guarantee
in \eqref{eq: moment matching error}. At smaller budgets the QDRL
error can reach the scale of the return support diameter.

\subsection{Maximum entropy reconstruction}
\label{sec:max-entropy}

The moment-matching bound in \eqref{eq: moment matching error} applies to every distribution on the same return interval that matches the computed moments. However, finitely many moments generally do not determine a unique distribution, so an additional reconstruction rule is needed. We choose maximum entropy, which yields a finite-dimensional exponential-family representation and permits sharper approximation guarantees under regularity assumptions. 

Maximum Entropy (MaxEnt) is a classical and widely studied approach to the
truncated moment problem, providing a principled way to select a single
distribution among those matching a prescribed set of moments
\citep{Mead1984MaxEnt}. In addition, the resulting solution admits a
finite-dimensional exponential-family representation, making the
reconstruction computationally tractable. However, the use of power
moments in Maximum Entropy reconstruction is known to lead to
increasingly ill-conditioned optimization problems as the moment order
grows. A well-established approach is therefore to express the moment
constraints in an orthogonal polynomial basis
\citep{silver1997calculation,bandyopadhyay2005maximum,
ding2011maximum,ding2016polynomial}.
Following this approach, we use
Chebyshev polynomials on $[-1,1]$, their natural domain of orthogonality.
In addition, the iterates in \eqref{eq:moment-iterates} may lead to catastrophic cancellation if performed in the original return scale. We must then perform the moment computation directly on the normalized domain $[-1,1]$.
\paragraph{Normalized moment propagation.}
Let
\[
\underline z^\pi(x,a):=\text{ess inf}\,Z^\pi(x,a),
\qquad
\overline z^\pi(x,a):=\text{ess sup}\,Z^\pi(x,a),
\]
which, by Proposition~\ref{prop:support_endpoints} in Appendix \ref{app: support bounds}, are the fixed points of 
\begin{equation*}
\label{eq:support-operators}
\begin{aligned}
(\underline{\mathcal I}^\pi v)(x,a)&:=\underline r(x,a)
  +\gamma\textstyle\min_{x':p(x'|x,a)>0}v(x',\pi(x')),\\
(\overline{\mathcal I}^\pi v)(x,a)&:=\overline r(x,a)
  +\gamma\textstyle\max_{x':p(x'|x,a)>0}v(x',\pi(x')),
\end{aligned}
\end{equation*}
respectively, where $\underline{r}, \overline r$ are the essential infimum and supremum of the reward distribution. For the finite horizon undiscounted case, the analogous result is provided in \cite{cho2025bellman}, Appendix C. 
Define \[
\zeta^\pi:=\frac{\overline z^\pi+\underline z^\pi}{2}, 
d^\pi:=\frac{\overline z^\pi-\underline z^\pi}{2},
\widetilde Z^\pi:=\frac{Z^\pi-\zeta^\pi}{d^\pi}\in[-1,1],\]
where all quantities are state-action dependent, and let
$\widetilde S^\pi$ be the first $m$ moments of $\widetilde Z^\pi$. We propagate the support endpoints jointly
with the moments and perform the Bellman iteration directly on
$[-1,1]$. The resulting recursion and its convergence are summarized
below and proved in Appendix \ref{app:normalized-moment-propagation}.

\begin{proposition}[Normalized moment iteration]
\label{prop:normalized-moment-iteration}
Let $(\pi_k,S^{(k)})_{k\ge0}$ follow
\eqref{eq:moment-iterates}, with
$S_0^{(0)}\equiv1$ and $S_i^{(0)}\equiv0$ for $i\ge1$. Set $ \underline z^{(0)}=\overline z^{(0)}=0$ and
\[
\underline z^{(k+1)}
=\underline{\mathcal I}^{\pi_k}(\underline z^{(k)}), \qquad
\overline z^{(k+1)}
=\overline{\mathcal I}^{\pi_k}(\overline z^{(k)})\]
\[
\zeta_k:=\frac{\overline z^{(k)}+\underline z^{(k)}}{2},
\qquad
d_k:=\frac{\overline z^{(k)}-\underline z^{(k)}}{2},
\]
 and assume $d_k>0$.
Conditionally on $(x,a)$, let
\small{\[
\kappa_k
:=
\gamma\frac{d_k(X',\pi_k(X'))}{d_{k+1}},
\widetilde R_k
:=
\frac{R+\gamma\zeta_k(X',\pi_k(X'))
-\zeta_{k+1}}
{d_{k+1}}.
\]}
Then, with $\widetilde S_0\equiv1$,
\begin{equation}
\label{eq:normalized-moment-operator}
\widetilde S_i^{(k+1)}(x,a)
=
\sum_{j=0}^i
\binom{i}{j}
\E\!\left[
\widetilde R_k^j\kappa_k^{\,i-j}
\widetilde S_{i-j}^{(k)}(X',\pi_k(X'))
\mid x,a
\right].
\end{equation}
Moreover,
$\lvert\widetilde S_i^{(k)}(x,a)\rvert\le1$ for all $i\le m$.
If $\pi_k\equiv\pi$ and $d^\pi>0$, then
\[
(\underline z^{(k)},\overline z^{(k)},
 \zeta_k,d_k,\widetilde S^{(k)})
\to
(\underline z^\pi,\overline z^\pi,
 \zeta^\pi,d^\pi,\widetilde S^\pi).
\]
Under Proposition~\ref{prop:moment-vi}, the same holds with
$\pi^\star$ when $\pi_k$ is greedy with respect to $S_1^{(k)}$.
\end{proposition}

\paragraph{MaxEnt formulation.} In this section we fix a policy $\pi$ (possibly optimal) and assume that the vector $\widetilde S^\pi$ has been computed. 
Let $T_i$ denote the $i$th Chebyshev polynomial and define by $c^\pi$ the Chebyshev moment vector of the normalized return, which is obtained directly from $\widetilde S^\pi$ by a linear change of polynomial basis. The maximum-entropy estimate solves
\begin{equation*}
\begin{aligned}
    &\max_{p\in L^1([-1,1])}
    \quad
    -\int_{-1}^{1}
    p(z)\log p(z)\,dz
    \\
    &\text{s.t.}\quad
    p\ge 0,\quad
    \int_{-1}^1 T_i(z)p(z)\,dz =c^\pi_i,\quad 
    i=0,\ldots,m.
\end{aligned}
\end{equation*}

When the feasible set contains a density with finite entropy, strict
concavity gives uniqueness \citep{Csiszar1975IDivergence}.
Moreover, by convex duality \citep{Borwein1991Duality}, the solution
belongs to the exponential family
\begin{equation}
\label{eq:maxent-exponential-family}
    p_\lambda(z)
    =
    \frac{
        \exp\left(
            \sum_{i=1}^{m}\lambda_i T_i(z)
        \right)
    }{
        Z(\lambda)
    }
\end{equation}
where $
    Z(\lambda)
    =
    \int_{-1}^{1}
    \exp\left(
        \sum_{i=1}^{m}\lambda_i T_i(z)
    \right)\,dz$
    is the normalizing constant.
The parameter $\lambda^\star$ associated with the maximum-entropy estimate $p_{\lambda^\star}$ is the unique minimizer of the strictly
convex dual objective
\begin{equation}
\label{eq:maxent-dual}
    J(\lambda)
    :=
    \log Z(\lambda)
    -
    \langle
        \lambda,
        c^\pi
    \rangle.
\end{equation}
and crucially it corresponds to the unique $\lambda \in \mathbb{R}^m$ such that $p_\lambda$ satisfies the given moment constraints \citep{BarronSheu1991Approximation}. 
We solve this finite-dimensional problem using Newton's method with line
search, using Gauss--Legendre quadrature to evaluate $J$, its gradient,
and its Hessian. The complete algorithm can be found in the Appendix~\ref{app:maxent-algo}.

\paragraph{KL guarantees.}
The MaxEnt choice inherits the bound $W_1$ in \eqref{eq:generic w1 bound} and also gives refined guarantees in Kullback--Leibler divergence under the assumption that
the true return distribution has a sufficiently regular density. 
Denote by $p$ the true density of the normalized return.
Following the approximation approach of \citep{BarronSheu1991Approximation}, the KL
error can be controlled by polynomial approximation of the log-density
$f=\log p$. Using Jackson's theorem on the best polynomial approximation of $f$, the following result is obtained.

\begin{theorem}[Convergence for smooth log-densities]
\label{thm:maxent-smooth}
Assume that $f=\log p$ satisfies
$f\in C^r([-1,1])$ for some $r\ge 1$, and let $m\ge 2r$.
Then
\[
    D_{\mathrm{KL}}
    \left(
        p\,\|\,p_{\lambda^\star}
    \right)
    \le
    \frac{\pi^{2r}}{2}
    \frac{
        \|f^{(r)}\|_\infty^2
    }{
        m^{2r}
    }
    \exp\left(
        \frac{
            \pi^r
            \|f^{(r)}\|_\infty
        }{
            m^r
        }
    \right).
\]
\end{theorem}
A more specialized analysis based on the orthonormal Chebyshev expansion of
$f=\log p$ yields Sobolev-type KL guarantees under $L^2$ regularity
assumptions. We defer the full statement and proof to
Theorem~\ref{thm:maxent-chebyshev} in
Appendix~\ref{app:proofs_max_entropy}.

\subsection{Numerical results}\label{sec:experiments}

We evaluate the moment-matching pipeline of Section~\ref{sec:moment-matching}
on two infinite-horizon discounted tabular MDPs with qualitatively different return
laws, against QDRL as the representative projection-based method.  We consider the \emph{retail} environment ($M=15$ inventory levels) which has a
smooth, nearly symmetric return law and the classical \emph{cliff}
environment \citep{SuttonBarto2018} which has a strongly left-skewed return law with a long tail generated by falls. All distributions are evaluated at a fixed
state-action pair $(x_0,a_0)$. For our method, we first run the normalized
moment value iteration of Proposition~\ref{prop:normalized-moment-iteration}
to compute the moments of the expected-return-optimal policy, and then
reconstruct its return distribution using Maximum Entropy. For QDRL we
evaluate this same previously computed optimal policy.
Reconstruction quality is measured against a reference empirical return law
obtained from $10$ million simulated trajectories.
\begin{figure}[h!]
  \centering
  \includegraphics[width=\linewidth]{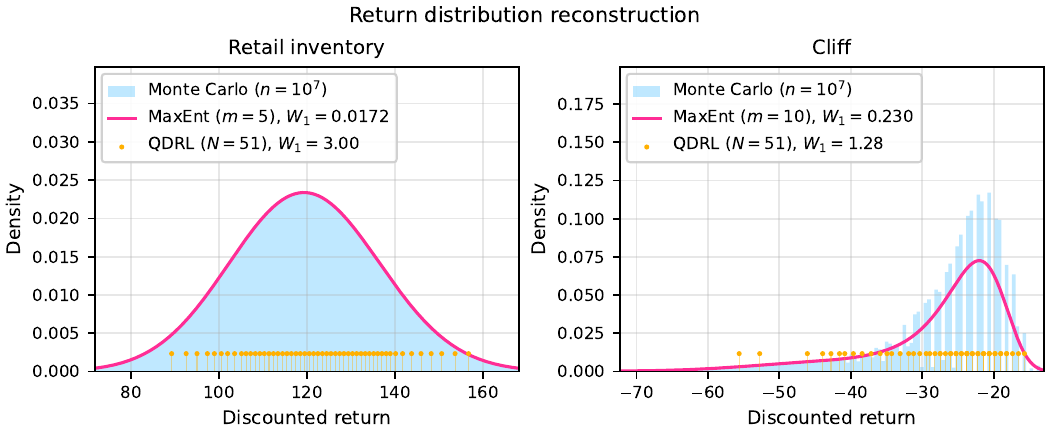}
\caption{
Return-distribution reconstruction at $\gamma=0.99$ for the
expectation-optimal policy $\pi^\star$.
MaxEnt uses $m=5$ moments on retail and $m=10$ on the cliff;
QDRL uses $N=51$ equal-mass atoms.
Both are compared with a reference empirical law from $10^7$
Monte Carlo trajectories.
}

  \label{fig:reconstruction}
\end{figure}

\paragraph{Reconstruction at a moderate budget.}
We assess whether a small number of moments is sufficient to recover
the return distribution accurately.
Figure~\ref{fig:reconstruction} compares MaxEnt reconstruction with
$m=5$ moments on retail and $m=10$ on the cliff against QDRL with
$N=51$ atoms. In both environments, MaxEnt closely follows the empirical
reference distribution and achieves a substantially lower $W_1$ error
than QDRL. The mechanism is
visible in the figure: QDRL's equal-mass atoms concentrate where the bulk of
the mass sits and are sparse in the tails, whereas the MaxEnt density
places mass continuously.

\begin{figure}[h]
  \centering
\includegraphics[width=\linewidth]{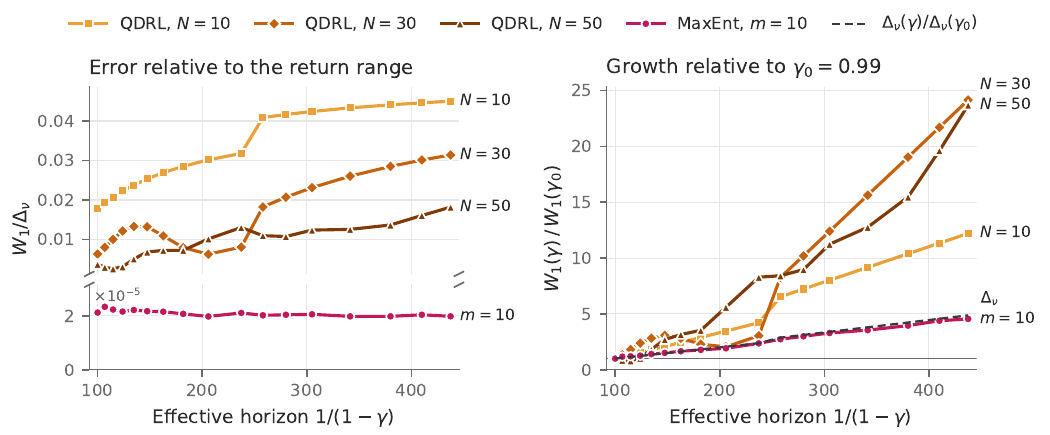}
  \caption{Reconstruction error against the effective horizon $1/(1-\gamma)$
on retail. The value of
$\gamma$ varies from $0.99$ to $0.9977$. Left: $W_1$ divided
by the return range $\Delta_\nu=\operatorname{ess\,sup}Z-\operatorname{ess\,inf}Z$
at $(x_0,a_0)$, the vertical axis is broken because the two methods differ
by three orders of magnitude. Right: each curve divided by its own value at
$\gamma_0=0.99$, with the growth of $\Delta_\nu$ itself (dashed) as
reference. }
  \label{fig:horizon}
\end{figure}
\paragraph{Dependence on the effective horizon.}
The moment-matching bound in \eqref{eq: moment matching error} depends on
$\gamma$ through the return range $\Delta_\nu$. The QDRL lower bound in
\eqref{eq:qdrl-lower} shows that repeated midpoint-quantile projection
can introduce additional horizon dependence. We examine this dependence
on retail at equal budget
$m=N=10$, and also run QDRL with $N=30$ and $N=50$ atoms. Figure~\ref{fig:horizon} illustrates this difference while varying $1/(1-\gamma)$ from $100$ to $437$.
 The left panel reports $W_1/\Delta_\nu$ to
factor out the growth in the return range in this experiment. The panel uses a broken $y$-axis because the reconstruction errors lie on very different scales.
After this normalization, the MaxEnt error remains essentially constant,
showing that its absolute growth is explained by $\Delta_\nu$ alone, whereas
QDRL continues to deteriorate as $\gamma\to1$ for every $N$. More atoms lower the QDRL error, but even with $N=50$ it stays two to three orders of magnitude above MaxEnt with $m=10$. The right panel reports, for each method, the reconstruction error
at discount factor $\gamma$ relative to its value at $\gamma_0=0.99$,
together with the analogous relative growth of $\Delta_\nu$. This normalization puts the MaxEnt and
QDRL curves on a directly comparable scale:
MaxEnt closely tracks the growth of the return range, while QDRL grows
substantially faster for all tested values of $N$.

\section{Finite-Sample Distributional Guarantees}
\label{sec:finite-sample}
We now study a sample-based version of the moment policy-evaluation procedure of Section \ref{sec:moment-matching}, assuming access to a simulator of the environment.

\paragraph{Noisy moment matching.}
From \eqref{eq: moment matching error} it follows that exact matching of the first $m$ power moments yields an $O(1/m)$
Wasserstein reconstruction guarantee, but this result is highly sensitive
to noise: retaining an $O(1/m)$ $W_1$ guarantee from noisy power moments
can require the moment errors to be exponentially small in $m$ \citep{Jin2023Moments}. Chebyshev
moments are substantially better conditioned for noisy distribution recovery
\citep{musco2025sharper}. Theorem 1 in \cite{musco2025sharper} offers a bridge between moment estimation and distributional error. They show that for $p,q$ probability measures on $[-1,1]$, and
$c_j(p):=\int T_j(z)\,dp(z)$, if
\begin{equation}
\label{eq:musco-cheb-main}
\sum_{j=1}^{m}
\frac{\bigl(c_j(p)-c_j(q)\bigr)^2}{j^2}
\le \Gamma^2,
\end{equation}
then
\begin{equation}\label{eq: cheb-w1}
  W_1(p,q)\le \frac{36}{m}+\Gamma.  
\end{equation}

\paragraph{Sampling model and moment iteration.}
We adopt the setting of \cite{rowland2024nearminimax}. Fix a policy $\pi$
and a reward function $r:\mathcal X\rightarrow [0,1]$ and assume access to a
simulator: one call returns, independently for every
$x\in\mathcal X$, a successor $X'\sim p^\pi(\cdot\mid x):=p(\cdot\mid x,\pi(x))$, and therefore
corresponds to $|\mathcal X|$ sampled transitions. We use the support bounds
$0\le Z^\pi(x)\le(1-\gamma)^{-1}$ as in \citet{rowland2024nearminimax}, 
so we consider the normalized return
$Y^\pi(x):=2(1-\gamma)Z^\pi(x)-1\in[-1,1]$ and do not use state-dependent Bellman-closed bounds of Section~\ref{sec:max-entropy}. Writing $\alpha(x):=(1-\gamma)\bigl(2r(x)-1\bigr)$, the normalized return
satisfies the distributional Bellman recursion
\[
Y^\pi(x)\overset{d}{=}\alpha(x)+\gamma\,Y^\pi(X'),
\qquad X'\sim p^\pi(\cdot\mid x),
\]
and this defines the normalized Bellman operator $\widetilde{\mathcal T}^\pi$: for a family $\eta=(\eta(x))_{x\in\mathcal X}$ of measures on
$[-1,1]$,
\[
(\widetilde {\mathcal T} ^\pi\eta)(x)
:=(b_x)_\#(P^\pi\eta)(x), \;
b_x(y):=\alpha(x)+\gamma y.
\]

We make $n$ independent calls to the sampler, obtaining for every state $x$
a batch
$X_1^x,\ldots,X_n^x\stackrel{\rm iid}{\sim}p^\pi(\cdot\mid x)$
that is drawn once and reused at every iteration. Initialize
$\widehat\mu_0^{(\ell)}\equiv1$ and
$\widehat\mu_j^{(0)}\equiv0$ for $j\ge1$, and for
$\ell=0,\ldots,L-1$ and $j=1,\ldots,m$ set
\begin{equation} \label{eq:empirical-moment-iteration}
\widehat\mu_j^{(\ell+1)}(x)
=
\sum_{i=0}^j
\binom{j}{i}
\alpha(x)^{j-i}\gamma^i
\frac1n\sum_{k=1}^n
\widehat\mu_i^{(\ell)}(X_k^x).
\end{equation}

\eqref{eq:empirical-moment-iteration} is exact moment policy evaluation \eqref{eq:moment-iterates} in the empirical MDP defined by
$\widehat P^\pi(x'\mid x)
:=
\frac1n\sum_{k=1}^n\mathbf 1\{X_k^x=x'\}$. 
Let $
c_j^\pi(x):=\E[T_j(Y^\pi(x))]
$ denote the Chebyshev moments of the normalized return. The estimated Chebyshev moments after $L$
iterations are obtained by the fixed triangular change of polynomial basis
$
\widehat c_{1:m}^{(L)}(x)
=
\operatorname{cheb}
\bigl(
1,\widehat\mu_1^{(L)}(x),\ldots,\widehat\mu_m^{(L)}(x)
\bigr).
$

 The main result of this section is Theorem \ref{thm:variance_chebyshev}, which provides a finite sample guarantee on the accuracy obtained in the discrepancy of \eqref{eq:musco-cheb-main} between the estimated $\widehat c_{1:m}^{(L)}(x)$ and true $c_{1:m}^\pi(x)$ chebyshev moments. 
 A key element to its proof is establishing the contraction of the normalized bellman operator in a metric we define next. 
 
 For probability measures $p,q$ on $[-1,1]$, let
$\widetilde p=(\arccos)_\#p$ and define
\[d_\theta(p,q)
:=\|F_{\widetilde p}-F_{\widetilde q}\|_{L^2([0,\pi])}\]\[
\overline d_\theta(\eta,\xi)
:=\max_x d_\theta(\eta(x),\xi(x)).
\]

 With this, we can provide the statements of the results of this section that are proven in Appendix \ref{app:cheb-cramer-proof}. 
\begin{theorem}
\label{thm:cheb-cramer-geometry}
The normalized Bellman operator is a contraction in $\overline d_\theta$: for any families $\eta,\xi$ of measures on $[-1,1]$,
\begin{equation}
\label{eq:dtheta-contraction-main}
\overline d_\theta(\widetilde {\mathcal T}^\pi\eta,\widetilde{\mathcal T}^\pi\xi)
\le
\gamma^{1/4}\overline d_\theta(\eta,\xi).
\end{equation}
\end{theorem}

\begin{theorem}[Finite-sample Chebyshev moment estimation]
\label{thm:variance_chebyshev}
Let $n\geq2$, and $\delta\in(0,1)$, and set
\[
\ell_{n,\delta}:=\log\frac{4|\mathcal X|(n|\mathcal X|+1)}{\delta}.
\]
With probability at least $1-\delta$, simultaneously for every integer $L\geq1$, every $x\in\mathcal X$, and every $m \in \mathbb{N}$,
\begin{equation}\label{eq:variance_moment_bound}
\left[\sum_{j=1}^{m}
\frac{\bigl(\widehat c_j^{(L)}(x)-c_j^\pi(x)\bigr)^2}{j^2}\right]^{1/2}
\leq\frac{\pi}{\sqrt2}
\left[\gamma^{L/4}
+2\sqrt{\frac{L\ell_{n,\delta}}{n}}
+24\frac{L\ell_{n,\delta}}{n}\right].
\end{equation}
In particular, for any $0<\Gamma\leq1$, let
\begin{equation}\label{eq:variance_calibration}
L_\Gamma:=\left\lceil\frac{4\log(\sqrt2\,\pi/\Gamma)}{\log(1/\gamma)}\right\rceil.
\end{equation}
If $L\geq L_\Gamma$ and
\begin{equation}\label{eq:variance_cor_samples}
n\geq128\pi^2\frac{L_\Gamma\ell_{n,\delta}}{\Gamma^2},
\end{equation}
then the left-hand side of \eqref{eq:variance_moment_bound} is at most $\Gamma$, simultaneously for every $x$ and $m \in \mathbb{N}$.
\end{theorem}

 Crucially, combining this estimate with \ref{eq:musco-cheb-main} and \ref{eq: cheb-w1} gives the following sample complexity for any moment-matching reconstruction.

\begin{corollary}[Sample complexity of moment-based return-distribution estimation]
\label{cor:variance_sample}
Let $\varepsilon\in(0,(1-\gamma)^{-1}]$ and $\delta\in(0,1)$.
Set $\Gamma=(1-\gamma)\varepsilon$, and take
\[
m\geq\left\lceil\frac{36}{\Gamma}\right\rceil,
\qquad L\geq L_\Gamma,
\]
where $L_\Gamma$ is defined in \eqref{eq:variance_calibration}.
There is a sufficient sample size
\[
n=\widetilde O\!\left(\frac{1}{(1-\gamma)^3\varepsilon^2}\right)
\]
per state such that, with probability at least $1-\delta$, every
family of probability measures $\widehat\nu_m(x)$ supported on
$[0,(1-\gamma)^{-1}]$ whose normalized Chebyshev moments match
$\widehat c_{1:m}^{(L)}(x)$ satisfies
\[
\max_{x\in\mathcal X}
W_1\bigl(\widehat\nu_m(x),\nu^\pi(x)\bigr)\leq\varepsilon.
\]
\end{corollary}
Notably, the rates provided by Theorem~\ref{thm:variance_chebyshev} for moment
estimation, and by
Corollary~\ref{cor:variance_sample} for distributional reconstruction, are minimax optimal up
to logarithmic factors. This follows from the fact that both the moment discrepancy
on the left-hand side of \eqref{eq:variance_moment_bound} and the $W_1$ discrepancy between two distributions
are upper bounds for the absolute difference of their expectations. Therefore, the known minimax sample complexity of order
$(1-\gamma)^{-3}\varepsilon^{-2}$ for estimating the expected return of a given policy \citep{azar2013minimax}
implies that our rates are also minimax. 
In particular, since the number of samples does not depend on $m$, estimating any
number of return moments (in the weighted discrepancy), or the return distribution by moment
matching (in $W_1$), is statistically no harder than estimating the expected return.

For distributional reconstruction, the same minimax rate was obtained for the categorical estimator of \citet{rowland2024nearminimax} in their accuracy regime $0<\varepsilon<(1-\gamma)^{-1/2}$. However, we attain this rate with  $m=O((1-\gamma)^{-1}\varepsilon^{-1})$ moments while the categorical guarantee of \citet[Theorem~5.1]{rowland2024nearminimax} needs $N_{\mathrm{cat}}\geq1+4(1-\gamma)^{-2}\varepsilon^{-2}$ categories. Our sufficient moment budget is therefore of \emph{square-root order} less than the sufficient category budget. These sufficient budgets are not meant to guide the practical choice of representation size. Their scaling nevertheless shows that the moment-based analysis guarantees the same order of accuracy using a reduced representation budget.

\section{Related Work}
\label{sec:related}

\paragraph{Projection-based DistRL.}
Many DistRL algorithms can be interpreted as numerical approximations of
\eqref{eq:general-drl}. Typically,
\[
\Pi_{\mathcal F}(\nu)
\in
\argmin_{\widehat\nu\in\mathcal F}
d(\widehat\nu,\nu)
\]
for some metric or divergence $d$. Table~\ref{tab:projections}
summarizes representative examples. We denote by
$\Fcat
=
\{
\sum_{i=1}^{N}p_i\delta_{z_i}:p\in\Delta_N
\}
$
the family with fixed atoms $z_1<\cdots<z_N$ and free masses, and by $
\Fpart
=
\{
1/N\sum_{i=1}^{N}\delta_{z_i}:z\in\mathbb R^N
\}
$
the family with free atoms and equal masses.

\begin{table}[h!]
\centering
\small
\setlength{\tabcolsep}{3.5pt}
\begin{tabular}{@{}lll@{}}
\toprule
Algorithm & $\mathcal F$ & $d$ \\
\midrule
CDRL / C51 \cite{Bellemare2017Distributional}
& $\Fcat$
& Cram\'er $\ell_2$ \\

QDRL / QR-DQN \cite{dabney2018qr}
& $\Fpart$
& $W_1$ \\

MMDRL / MMDQN \cite{nguyen2021distributional}
& $\Fpart$
& $\mathrm{MMD}_k$ \\

SinkhornDRL \cite{sun2024distributional}
& $\Fpart$
& $\overline W_{c,\varepsilon}$ \\
\bottomrule
\end{tabular}
\caption{Representative finite-dimensional projection-based DistRL methods.}
\label{tab:projections}
\end{table}

\paragraph{Statistical-functional interpretation of existing methods.}
In the statistical-functional view introduced in Section~\ref{sec:drl}, CDRL represents expectations of
piecewise-linear functions, QDRL quantiles at fixed levels,
and EDRL also introduced in \citep{Rowland2019StatisticsSamples} learns expectiles.
MMDRL and SinkhornDRL from table \ref{tab:projections} instead fit free particles through
distributional losses and do not correspond to a fixed finite
collection of statistical functionals. More sophisticated quantile-based methods also fall outside
finite-dimensional SFDP. IQN~\citep{dabney2018implicit} parameterizes the
quantile function and evaluates it at sampled quantile levels, while
FQF~\citep{yang2019fully} additionally learns the quantile levels themselves.

\paragraph{Relation to implicit moment matching.}
Although MMDRL~\citep{nguyen2021distributional} also uses
the terminology of moment matching, its mechanism differs.
It fits $N$ particles to a Bellman target by minimizing MMD.
For the Gaussian kernel
$k(z,z')=\exp(-(z-z')^2/(2\sigma^2))$,
\[
  \mathrm{MMD}^2(\mu,\nu)
  =
  \sum_{n\geq0}
  \frac{
    \bigl(\widetilde m_n(\mu)-\widetilde m_n(\nu)\bigr)^2
  }{\sigma^{2n}n!},
\]
where
$\widetilde m_n(\mu)
:=\E_{Z\sim\mu}[e^{-Z^2/(2\sigma^2)}Z^n]$.
This implicitly matches infinitely many weighted moments,
whereas our recursion explicitly propagates a prescribed
number of polynomial moments and reconstructs a distribution
only afterward.

\paragraph{Moments as learnable statistics.}
\citet{cho2025bellman} study which statistics of the return can be learned from
sampled transitions. They introduce Bellman unbiasedness and show that moments are
the only finite families of statistics that are both Bellman closed and estimable
without bias. Their algorithm, SF-LSVI, estimates moments
with general function approximation and comes with a regret guarantee for
expected-return maximization in episodic MDPs. However, it solves at every stage of every episode a regression over the whole
function class on all past data. With a neural network class, each of these regressions would mean
training to optimality, and no implementation is reported. In contrast, MaxEnt-DQN described in the next section is meant to be a practical deep RL algorithm built from the moment recursion. 

\section{MaxEnt-DQN}
\label{sec:maxent-dqn}

We now turn our framework into a model-free DistRL algorithm. We use the moment recursion to train a neural agent to learn the expected-return optimal policy from sampled transitions. The network predicts the natural parameters \(\lambda\) of the exponential family in \eqref{eq:maxent-exponential-family}, which ensures that its predicted moments correspond to a valid distribution. The Bellman recursion supplies the target moments, and the weighted Chebyshev discrepancy from Section \ref{sec:finite-sample} provides the loss for fitting them.

\paragraph{MaxEnt-DRL.}
Assume that return distributions are supported on a known interval
$[v_{\min},v_{\max}]$, and let $\widetilde Z$ denote the return normalized to
$[-1,1]$. We represent the normalized return distribution at each
state-action pair by a member of the exponential family
\eqref{eq:maxent-exponential-family}. More precisely, let
$\lambda_\theta:\mathcal X\times\mathcal A\to\mathbb R^m
$
be a parametric model, with trainable parameters $\theta$, and let
$\widetilde Z_\theta(x,a)$ have density
$p_{\lambda_\theta(x,a)}$ on $[-1,1]$. Crucially, the MaxEnt reconstruction associated with a
moment vector is the unique member of the exponential
family~\eqref{eq:maxent-exponential-family} matching those moments. We therefore learn
$\lambda_\theta$ through the moment vector induced by
$p_{\lambda_\theta(x,a)}$. Since polynomial moments are Bellman closed, a
single transition $(x,a,r,x')$ provides a target moment vector directly from
the moment Bellman equation, without reconstructing or projecting a target
distribution. We evaluate $p_\lambda$ on a fixed Gauss--Legendre grid
$\{(y_g,\omega_g)\}_{g=1}^{N_q}$. Its power moments
$\mu_j(\lambda)=\sum_g p_{\lambda,g}y_g^j$ and Chebyshev moments
$c_j(\lambda)=\sum_g p_{\lambda,g}T_j(y_g)$ are then computed directly.
We denote by $\operatorname{cheb}$ the same fixed triangular change of basis
from power to Chebyshev moments used in Section~\ref{sec:finite-sample}.
Given the Bellman target power moments $\widehat\mu$, we first set
$\widehat c=\operatorname{cheb}(\widehat\mu)$ and then fit the current
prediction using the weighted Chebyshev loss from \eqref{eq:musco-cheb-main}. 
\[
\mathcal L_{\mathrm{ME}}
\bigl(\theta;x,a,r,x'\bigr)
=
\sum_{k=1}^m
\frac{1}{k^2}
\left(
\widehat c_k
-
c_k\bigl(\lambda_\theta(x,a)\bigr)
\right)^2.
\]
In this context, $\mathcal L_{\mathrm{ME}}$ controls the
$W_1$ distance between the predicted return distribution and the Bellman
target. Thus, without explicitly reconstructing or projecting the target
distribution, MaxEnt-DRL performs the update entirely in moment space while
minimizing a principled surrogate for the distributional $W_1$ error.

We call this generic representation and learning rule \emph{MaxEnt-DRL}.
Algorithm~\ref{alg:maxent_drl} summarizes a one-step update.

\begin{algorithm}[h!]
\caption{MaxEnt-DRL}
\label{alg:maxent_drl}
\begin{algorithmic}
\Require $m$, grid $\{(y_g,\omega_g)\}_{g=1}^{N_q}$,
         support $[v_{\min},v_{\max}]$
\Statex \textbf{input} $x,a,r,x',\gamma$
\State $a^\star\gets\argmax_{a'}\mu_1(\lambda_{\bar\theta}(x',a'))$
\State $\bar v\gets(v_{\max}+v_{\min})/2$, $D\gets(v_{\max}-v_{\min})/2$
\State $\widetilde r\gets\bigl(r-(1-\gamma)\bar v\bigr)/D$
\State $\widehat\mu_k\gets
\sum_{j=0}^{k}\binom{k}{j}\widetilde r^{\,k-j}\gamma^j
\mu_j(\lambda_{\bar\theta}(x',a^\star))$, \quad $k=0,\ldots,m$
\State $\widehat c\gets\operatorname{cheb}(\widehat\mu)$
\Statex \textbf{output}
$
\mathcal L_{\mathrm{ME}}
=\sum_{k=1}^{m}\frac1{k^2}
\left(\widehat c_k-c_k(\lambda_\theta(x,a))\right)^2$
\end{algorithmic}
\end{algorithm}

\paragraph{MaxEnt-DQN.}
MaxEnt-DQN is the deep-control instantiation of MaxEnt-DRL obtained by
parameterizing $\lambda_\theta$ with a neural network and embedding
the above loss in the standard DQN framework. The network
outputs $|\mathcal A|\times m$ natural parameters, one $m$-dimensional vector
per action, and training uses experience replay and a target network with
parameters $\bar\theta$. The complete pipeline is given in
Appendix~\ref{app:maxent_dqn}.
\begin{remark}\label{rem:lambda-param}
    
A straigtforward application of our DDP method of Section \ref{sec:moment-matching} would be to have the network output directly the first $m$ return moments. This however is not desirable because these moments must satisfy joint constraints. For example, the first two power moments of a law on $[-1,1]$ must satisfy $\mu_1^2 \leq \mu_2 \leq 1$, a constraint that
an unconstrained output layer need not satisfy. Our proposed parametrization through the natural parameters $\lambda \in \mathbb{R}^m$ instead provides  unconstrained
coordinates for the moment predictions, moreover the map from $\lambda \in \mathbb{R}^m$
to the first $m$ Chebyshev moments of $p_\lambda$ is a bijection onto the
interior of the feasible moment set. Experiments showing the poorer performance of direct moment prediction compared with MaxEnt-DQN are provided in Appendix \ref{app:lambda-param}.

\end{remark}

\subsection{Experiments on the DeepMind Control Suite}
\label{sec:dmc-control}

We evaluate MaxEnt-DQN on six DeepMind Control Suite
tasks \citep{tassa2018deepmind}, comparing it with plain DQN and three
closely related distributional baselines that we presented in table \ref{tab:projections}: C51 \citep{Bellemare2017Distributional}
and QR-DQN \citep{dabney2018qr}, representing SFDP-based
approaches, and MMDQN \citep{nguyen2021distributional},
which performs implicit moment matching.
\begin{figure*}[h!]
  \centering
  \includegraphics[width=0.92\linewidth]{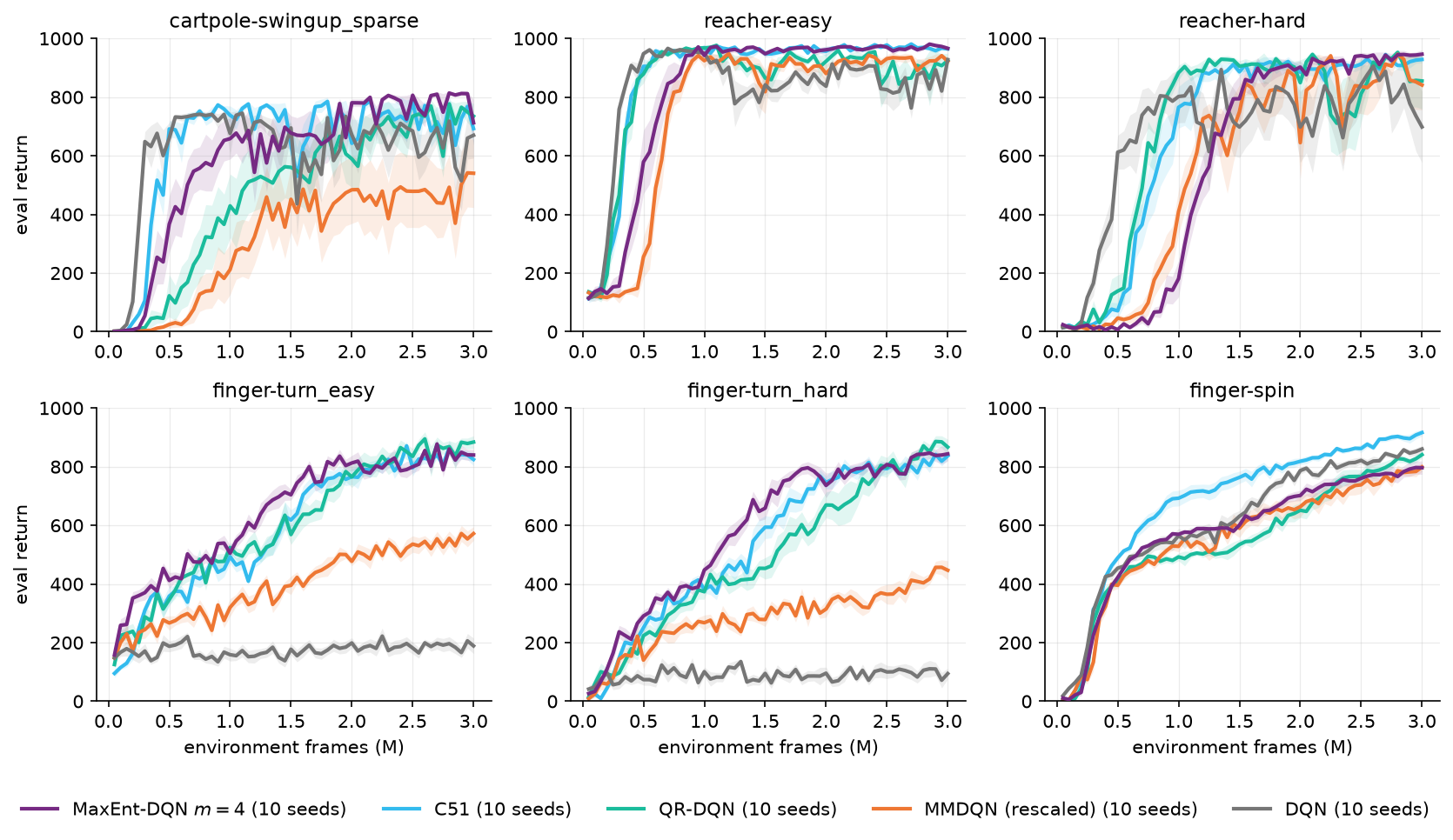}
  \caption{%
Greedy-evaluation return on six DeepMind Control Suite tasks for DQN, C51
($51$ atoms), QR-DQN ($51$ quantiles), MMDQN ($51$ particles), and MaxEnt-DQN ($4$ moments).
Lines show the mean over $10$ seeds and bands $\pm1$ standard error; evaluations use
$20$ greedy episodes every $25\,000$ decisions.%
}
  \label{fig:dmc-control}
\end{figure*}

The tasks include dense and sparse rewards and one- and
two-dimensional continuous action spaces.
We discretize each action coordinate into 11 bins and use
their Cartesian product, giving $|\mathcal A|\in\{11,121\}$. All agents share
a two-layer MLP trunk of width 256 and a fixed set of
training hyperparameters, differing only in their heads and losses.
C51, QR-DQN, and MMDQN use 51 atoms, quantiles, and
particles, respectively;
MMDQN uses the kernel bandwidths of \citet{nguyen2021distributional},
rescaled for returns in $[0,200]$.
MaxEnt-DQN uses $m=4$ moments per action, selected by the ablation over $m$
in Appendix~\ref{app:dmc-details} (Table~\ref{tab:dmc-m-ablation}), where returns vary little for $3\le m\le 12$.

We use $\gamma=0.99$, action repeat $k=2$, and 3-step
Bellman targets, following existing DMC configurations
\citep{yarats2022mastering,seyde2023solving}. C51 and MaxEnt-DQN share the return support
$[v_{\min},v_{\max}]=[0,k/(1-\gamma)]=[0,200]$.
All agents use Adam with learning rate $3\times10^{-4}$,
minibatches of 64 transitions, Double-DQN action selection,
and soft target updates with $\tau=0.005$.
Training uses 32 parallel environments and an
$\varepsilon$-greedy policy, with $\varepsilon$ decreasing
from 1 to 0.01 over the first $10\%$ of training.
We train each method with 10 seeds for $3$M frames, evaluating the greedy policy
($\varepsilon=0$) over 20 episodes every $25\,000$ decisions.
We additionally evaluate the best and final checkpoints
of each run on 100 fresh episodes and the results are provided in tables in Appendix \ref{app:dmc-details}.
Appendix~\ref{app:compute} reports the time and memory cost of one update for every method: on these tasks, all agents take between $1.1$ and $2.6$,ms, and for larger action sets MaxEnt-DQN runs about as fast as C51, QR-DQN and MMDQN while using $5$ to $11$ times less memory.
All experiments run on a single NVIDIA L40S GPU.
Full hyperparameters are also
provided in Appendix~\ref{app:dmc-details}.

\paragraph{Results.}
Figure~\ref{fig:dmc-control} shows that MaxEnt-DQN, with only four moments per action,
matches the best baseline on most tasks.
It starts improving later on the \texttt{reacher} tasks but ends highest on both,
and it is strongest over the last million frames on \texttt{cartpole-swingup\_sparse}.
On the \texttt{finger-turn} tasks it learns fastest before ending level with C51,
slightly below QR-DQN; on \texttt{finger-spin}, C51 is best.
DQN fails on both \texttt{finger-turn} tasks, and MMDQN trails the other distributional methods.
The independent evaluations
(Tables~\ref{tab:dmc-reeval-best} and~\ref{tab:dmc-reeval-final},
Appendix~\ref{app:dmc-details}) confirm this: averaged over tasks,
MaxEnt-DQN is within $13$ points of the best method for both best
($869$ vs.\ $882$, QR-DQN) and final checkpoints ($856$ vs.\ $861$, C51).

\section{Conclusion}
Bellman closure lets us propagate moments exactly and defer reconstruction
until the end of distributional dynamic programming. For a known model,
the resulting $W_1$ guarantee depends on the discount factor through the
return support diameter. Our lower bound shows that repeated
midpoint-quantile projection incurs an additional effective-horizon factor
in the worst case before the error saturates at that diameter. The tabular
experiments show substantially lower reconstruction errors for maximum
entropy than for QDRL on the instances studied.

Building on the moment-matching literature, we further propose the use of a weighted discrepancy between Chebyshev moments that directly controls Wasserstein recovery. This provides a common tool for two learning settings. 
First, for policy evaluation with known rewards and access to
a simulator, we establish a finite-sample bound on the estimation
error of the moments in this discrepancy. We then use this bound to show
that moment matching recovers the return distribution in $W_1$ with
minimax-optimal sample complexity up to logarithmic factors. Second, the moment discrepancy
provides a principled loss for training deep RL agents, allowing
distributional Bellman targets to be approximated while remaining entirely in
moment space. Finally, specializing the reconstruction to the Maximum Entropy
principle yields refined theoretical guarantees in the known-MDP setting and
provides the parametric distributional representation underlying MaxEnt-DQN.
Experiments on the DeepMind Control Suite show that this compact
moment-based representation is competitive with standard DistRL
baselines.

\bibliographystyle{plainnat}
\bibliography{main}

\clearpage
\appendix
\section*{Supplementary Materials}

\section{Proof of Proposition~\ref{prop:moment-vi}}
\label{app:control}

Let $T$ denote the usual Bellman optimality operator,
\[
(TQ)(x,a)
:=
\E[R\mid x,a]
+
\gamma
\E\!\left[
    \max_{a'\in\mathcal A}Q(X',a')
    \,\middle|\,x,a
\right],
\]
whose unique fixed point is $Q^\star$. Since $\pi_k$ is greedy with
respect to $S_1^{(k)}$, taking $i=1$ in
\eqref{eq:moment-operator} gives
\begin{align*}
S_1^{(k+1)}(x,a)
&=
\E[R\mid x,a]
+
\gamma
\E\!\left[
S_1^{(k)}(X',\pi_k(X'))
\mid x,a
\right] \\
&=
\E[R\mid x,a]
+
\gamma
\E\!\left[
\max_{a'\in\mathcal A}S_1^{(k)}(X',a')
\mid x,a
\right] \\
&=
(TS_1^{(k)})(x,a).
\end{align*}
Hence, by the $\gamma$-contractivity of $T$,
\begin{equation}
\label{eq:first-moment-convergence}
\|S_1^{(k)}-Q^\star\|_\infty
\le
\gamma^k
\|S_1^{(0)}-Q^\star\|_\infty .
\end{equation}

Since $\pi^\star$ is unique and $\mathcal X,\mathcal A$ are finite,
the optimality gap
\[
\Delta
:=
\min_{x\in\mathcal X}
\min_{a\neq\pi^\star(x)}
\Bigl[
Q^\star(x,\pi^\star(x))-Q^\star(x,a)
\Bigr]
\]
is strictly positive. Let
\[
D:=\|S_1^{(0)}-Q^\star\|_\infty
\]
and choose $K$ such that $\gamma^K D<\Delta/2$. Then, for every
$k\ge K$, $x\in\mathcal X$, and $a\neq\pi^\star(x)$,
\begin{align*}
S_1^{(k)}(x,\pi^\star(x))
&>
Q^\star(x,\pi^\star(x))-\frac{\Delta}{2} \\
&\ge
Q^\star(x,a)+\frac{\Delta}{2} \\
&>
S_1^{(k)}(x,a).
\end{align*}
Thus $\pi^\star(x)$ is the unique greedy action with respect to
$S_1^{(k)}(x,\cdot)$, and therefore
\[
\pi_k=\pi^\star,
\qquad k\ge K.
\]
Consequently, from iteration $K$ onward,
\[
S^{(k+1)}
=
B_{(m)}^{\pi^\star}S^{(k)}.
\]
The tail of the sequence is therefore moment policy evaluation for
$\pi^\star$. By Proposition~8.7 of \citet{bdr2023},
\[
S^{(k)}\longrightarrow S^{\pi^\star},
\]
which proves the result.

\subsection{The case of non-unique optimal policies}
\label{app:control-nonunique}

When the optimal policy is not unique, the first moment still follows
ordinary value iteration, but the higher moments may depend on how
ties between greedy actions are resolved. Here we provide the proof of Proposition \ref{prop:fail}. 
 
\begin{proof}
\emph{(i).} 
\begin{figure}[h!]
\centering
\begin{tikzpicture}[
   ->,>={Stealth[length=2mm]},semithick,
   every state/.style={minimum size=8mm,inner sep=1pt},
   every loop/.style={looseness=9},
   lbl/.style={font=\small}]
  \node[state] (x) {$x$};
  \path (x) edge[loop above] node[lbl,above=1mm] {$a_1:\ R\equiv1$} (x);
  \path (x) edge[loop below] node[lbl,below=1mm]
        {$a_2:\ R\in\{0,2\}$ w.p.\ $\tfrac12$} (x);
\end{tikzpicture}

\label{fig:mdp-single}
\end{figure}

Take a single nonterminal state $x$ with two self-looping
actions,
\[
  R_{a_1}\equiv1,
  \qquad
  R_{a_2}=\begin{cases}0&\text{w.p. }\tfrac12,\\ 2&\text{w.p. }\tfrac12,\end{cases}
\]
so $\mathbb E[R_{a_1}]=\mathbb E[R_{a_2}]=1$ and
$\mathbb E[R_{a_1}^2]=1$, $\mathbb E[R_{a_2}^2]=2$. Both actions have
value $q^\star:=(1-\gamma)^{-1}$ and are therefore optimal.
 
Because the two rewards have the same mean, one application of~\eqref{eq:moment-operator} at
$i=1$ gives, for both $a$,
\[
  S^{(k+1)}_1(x,a)=1+\gamma\,S^{(k)}_1\bigl(x,\pi_k(x)\bigr)
  =1+\gamma\max_{a'}S^{(k)}_1(x,a') ,
\]
so the two actions are tied in the first coordinate from $k=1$ onward,
\emph{whatever} $S^{(0)}$ is; writing $q_k:=S^{(k)}_1(x,a_1)$ for
$k\ge1$ we have $q_{k+1}=1+\gamma q_k$ and hence $q_k\to q^\star$. In
particular every selection is greedy at every $k\ge1$. Taking $i=2$
in~\eqref{eq:moment-operator},
\[
  S^{(k+1)}_2(x,a)=\mathbb E[R_a^2]+2\gamma q_k
   +\gamma^2S^{(k)}_2\bigl(x,\pi_k(x)\bigr),
\]
so $S^{(k)}_2(x,a_2)-S^{(k)}_2(x,a_1)=1$ for $k\ge1$, and with
$w_k:=S^{(k)}_2(x,a_1)$,
\begin{equation}\label{eq:wrec}
  w_{k+1}=1+2\gamma q_k+\gamma^2\Bigl(w_k+\mathbf 1\{\pi_k(x)=a_2\}\Bigr).
\end{equation}
Holding $\pi_k\equiv\pi_1$ or $\pi_k\equiv\pi_2$ in \eqref{eq:wrec} gives
the two limits
\[
  w^{\pi_1}=\frac{1+2\gamma q^\star}{1-\gamma^2},
  \qquad
  w^{\pi_2}=w^{\pi_1}+\frac{\gamma^2}{1-\gamma^2}>w^{\pi_1} .
\]
Fix $\theta\in(w^{\pi_1},w^{\pi_2})$. Let $g$ select the unique maximizer
of $S_1(x,\cdot)$ when the first moments differ. When they are tied,
let $g$ select $a_2$ if $S_2(x,a_1)<\theta$, and $a_1$ otherwise.
This defines a greedy selection rule for every input moment vector;
the tie-breaking case applies from $k=1$ onward. Suppose $w_k\to w_\infty$. Since $q_k\to q^\star$,
\eqref{eq:wrec} forces $\gamma^2\mathbf 1\{\pi_k(x)=a_2\}$ to converge;
taking only the values $0$ and $\gamma^2$, its limit is one of them, so
$w_\infty=w^{\pi_1}$ or $w_\infty=w^{\pi_2}$. If $w_\infty=w^{\pi_1}<\theta$ then
$w_k<\theta$ for all large $k$, so $\pi_k\equiv\pi_2$ eventually and
$w_k\to w^{\pi_2}\ne w_\infty$; if $w_\infty=w^{\pi_2}>\theta$ then
$\pi_k\equiv\pi_1$ eventually and $w_k\to w^{\pi_1}\ne w_\infty$. Both are
contradictions, so $(w_k)$ does not converge, for any $S^{(0)}$.
 
\emph{(ii).} 
\begin{figure}[h!]
\centering
\begin{tikzpicture}[
   ->,>={Stealth[length=2mm]},semithick,
   every state/.style={minimum size=7.5mm,inner sep=0pt},
   node distance=10mm and 12mm,
   lbl/.style={font=\small},
   rw/.style={font=\footnotesize,inner sep=1pt}]
  \node[state] (y) {$y$};
  \node[state,left=of y] (x) {$x$};
  \node[state,above right=of y] (u) {$u$};
  \node[state,right=of u] (v) {$v$};
  \node[state,below right=of y] (w) {$w$};
  \node[state,right=17mm of w] (e) {$\varnothing$};
 
  \path (x) edge (y);
  \path (y) edge node[lbl,above left=-0.5mm] {$a_1$} (u);
  \path (y) edge node[lbl,below left=-0.5mm] {$a_2$} (w);
  \path (u) edge[bend left=20] (v);
  \path (v) edge[bend left=20] (u);
  \path (w) edge node[rw,above] {$R=\pm1$} (e);
  \path (e) edge[loop right,looseness=7] (e);
\end{tikzpicture}

\label{fig:mdp-five}
\end{figure}

Take states $\{x,y,u,v,w\}$ and an absorbing zero-reward
state. All rewards vanish except at $w$, which pays $\pm1$ with
probability $\tfrac12$ each and then moves to the absorbing state; $x$
moves deterministically to $y$; at $y$, action $a_1$ moves to $u$ and
$a_2$ to $w$; and $u,v$ form a deterministic zero-reward two-cycle. All
expected returns vanish, so $Q^\star\equiv0$ and both actions at $y$ are
optimal; writing $\pi_1,\pi_2$ for the policies choosing $a_1$,
respectively $a_2$, at $y$,
\begin{equation}\label{eq:twosecond}
  S^{\pi_1}_2(x,\cdot)=0,
  \qquad
  S^{\pi_2}_2(x,\cdot)=\gamma^4 .
\end{equation}
Initialize $S^{(0)}\equiv0$ except
$S^{(0)}_1(u,\cdot)=\varepsilon$ and $S^{(0)}_1(v,\cdot)=-\varepsilon$
for some $\varepsilon>0$. As in the proof of Proposition~\ref{prop:moment-vi}, the first coordinate runs ordinary
value iteration whatever the rule, so the two-cycle gives
$S^{(k)}_1(u,\cdot)=(-\gamma)^{k}\varepsilon$ and hence, for $k\ge1$,
\[
  S^{(k)}_1(y,a_1)=\gamma(-\gamma)^{k-1}\varepsilon\ne0=S^{(k)}_1(y,a_2).
\]
The maximizer at $y$ is therefore a singleton at every $k\ge1$, equal to
$a_1$ for $k$ odd and $a_2$ for $k$ even; since a greedy rule must select
from the maximizer set, the policy sequence is the same for every rule.
As the reward at $x$ vanishes and $x$ has one action,
$S^{(k+1)}_2(x,\cdot)=\gamma^2S^{(k)}_2\bigl(y,\pi_k(y)\bigr)$, while for
$k\ge2$ one has $S^{(k)}_2(y,a_1)=0$ and
$S^{(k)}_2(y,a_2)=\gamma^2S^{(k-1)}_2(w,\cdot)=\gamma^2$. Hence
$S^{(k)}_2(x,\cdot)$ alternates between $0$ and $\gamma^4$ and does not
converge. 
\end{proof}

\section{Support-Based Bellman-Closed Statistics and Normalized Moment Propagation}\label{app: support bounds}
For a probability measure $\mu$ on $\mathbb{R}$, define 
\[
\underline{s}(\mu):=\operatorname*{ess\,inf}_{Z\sim\mu} Z= \sup \{ r \in \mathbb R: \; \mathbb P (Z<r) =0\},
\]
and
\[\overline{s}(\mu):=\operatorname*{ess\,sup}_{Z\sim\mu} Z =\inf \{r \in \mathbb R: \; \mathbb P ( Z>r)=0\}.
\]
We also write $\underline{s}(Z)$ for the essential infimum of the random variable $Z$, and analogously $\overline{s}(Z)$ for the essential supremum.
In this section, we show that \(\underline{s}\) and \(\overline{s}\) are Bellman-closed statistics of the return distribution. This property is a key ingredient of our method: it enables the rescaling step that ensures the algorithm remains numerically stable.
 For $(x,a)$, write
\[
\underline{z}^\pi(x,a):=\underline{s}\bigl(\nu^\pi(x,a)\bigr),\qquad
\overline{z}^\pi(x,a):=\overline{s}\bigl(\nu^\pi(x,a)\bigr),
\]
and similarly $\underline{r}(x,a):=\underline{s}(\rho(x,a))$ and
$\overline{r}(x,a):=\overline{s}(\rho(x,a))$.

\begin{proposition}
\label{prop:support_endpoints}
For all $(x,a)$,
\begin{align*}
\underline{z}^\pi(x,a)
= \underline{r}(x,a)
\quad+ \gamma\min\Bigl\{\underline{z}^\pi\bigl(x',\pi(x')\bigr):
\quad p(x'\mid x,a)>0\Bigr\},\\
\overline{z}^\pi(x,a)
= \overline{r}(x,a)
\quad+ \gamma\max\Bigl\{\overline{z}^\pi\bigl(x',\pi(x')\bigr):
\quad p(x'\mid x,a)>0\Bigr\}.
\end{align*}
In particular, $\{\underline{s},\overline{s}\}$ is Bellman-closed.
\end{proposition}
\begin{proof}
We first recall two elementary facts about essential infima/suprema.

\noindent\textbf{Fact (finite mixtures).}
Let $I$ be a finite index set and let $X$ be a real-valued random variable
with law $\mu\in\mathcal M_1(\mathbb R)$. Assume that $\mu$ is given by the mixture
$\mu=\sum_{i\in I}w_i\mu_i$, with $\sum_i w_i=1$ and
$\{\mu_i\}_{i\in I}\subset\mathcal M_1(\mathbb R)$.
Let us denote $I_+:=\{i:\,w_i>0\}$, and let $X_i \sim \mu_i$ for $ i \in I$. Then
\[
\underline{s}(X)=\min_{i\in I_+}\underline{s}(X_i),
\qquad
\overline{s}(X)=\max_{i\in I_+}\overline{s}(X_i).
\]
To see the first identity, set $m:=\min_{i\in I_+}\underline{s}(X_i)$.
For any $\alpha<m$, we have $\mathbb{P}(X_i<\alpha)=0$ for every $i\in
I_+$, hence
\[
\mathbb{P}(X<\alpha)=\sum_{i\in I_+} w_i\,\mathbb{P}(X_i<\alpha)=0,
\]
so $\alpha$ is an a.s.\ lower bound for $X$. Thus $\underline{s}(X)\ge
m$.  Conversely, if $\alpha>m$, pick $i^\star\in I_+$ with
$\underline{s}(X_{i^\star})<\alpha$.  By definition of essential
infimum, $\mathbb{P}(X_{i^\star}<\alpha)>0$, hence
\[
\mathbb{P}(X<\alpha)\ \ge\ w_{i^\star}\,\mathbb{P}(X_{i^\star}<\alpha)\ >\ 0,
\]
so $\alpha$ cannot be an a.s.\ lower bound for $X$. Therefore
$\underline{s}(X)\le m$, and the equality follows. The essential
supremum identity is analogous.

\medskip
\noindent\textbf{Fact (positive scaling).}
Let $X$ be a random variable and let $\gamma>0$. Then
\[
\underline{s}(\gamma X)=\gamma\,\underline{s}(X),
\qquad
\overline{s}(\gamma X)=\gamma\,\overline{s}(X).
\]
Indeed $\mathbb{P}(\gamma X<\gamma\alpha)=\mathbb{P}(X<\alpha)$ for every
$\alpha\in\mathbb R$, so the map $\alpha\mapsto\gamma\alpha$ is a bijection
between the two sets whose suprema define $\underline{s}(X)$ and
$\underline{s}(\gamma X)$. The essential supremum identity is analogous.

\medskip
We now prove the proposition.

\medskip
\noindent\textbf{Finiteness.}
The reward distributions have uniformly bounded support, say
$|R|\le r_{\max}$ a.s.\ for all $(x,a)$. Hence
$|Z^\pi(x,a)|\le\sum_{h\ge0}\gamma^h r_{\max}=r_{\max}/(1-\gamma)$ a.s., so
$\underline{z}^\pi(x,a)$ and $\overline{z}^\pi(x,a)$ are finite for every
$(x,a)$.

\medskip
\noindent\textbf{Bellman recursion for $\underline{z}^\pi$.}
Fix a state-action pair $(x,a)$.  Let $R$
be the immediate reward with law $\rho(x,a)$, and let $X'$ be
the next state with law $p(\cdot\mid x,a)$. Under policy $\pi$, the
return from the next step onward is a random variable
$Z'$ whose law is  given by the mixture
$ \sum_{x'\in \mathcal X} p(x'|x,a)\nu^\pi(x',\pi(x'))$. Therefore, from the \textbf{Fact (finite mixtures)} we obtain
\[
\underline{s}(Z')
=\min_ { x'\in \mathcal X}\Bigl\{\underline{z}^\pi(x',\pi(x')):\ p(x'\mid x,a)>0\Bigr\}.
\]
By~\eqref{eq:drl-rv}, $Z^\pi(x,a)\overset{d}{=}R+\gamma Z'$, where $Z'$ is
independent of $R$ conditional on $(X_0, A_0) = (x,a)$.  By
definition of essential infimum, for any $\varepsilon>0$ we have
$\mathbb{P}(R\le \underline{r}(x,a)+\varepsilon)>0$ and
$\mathbb{P}(Z'\le \underline{s}(Z')+\varepsilon)>0$,
hence conditionally on $(X_0, A_0)=(x,a)$
\[
\begin{aligned}
&\mathbb{P}\!\left(Z^\pi(x,a) \le \underline{r}(x,a)+\gamma\,\underline{s}(Z')+(1+\gamma)\varepsilon\right)\\
&\quad\ge \mathbb{P}\bigl(R\le \underline{r}(x,a)+\varepsilon\bigr)\,
   \mathbb{P}\bigl(Z'\le \underline{s}(Z')+\varepsilon\bigr)>0
\end{aligned}
\]
which shows $\underline{z}^\pi(x,a)\le
\underline{r}(x,a)+\gamma\,\underline{s}(Z')$.  Conversely, almost
surely $R\ge \underline{r}(x,a)$ and, by the \textbf{Fact (positive
scaling)}, $\gamma Z'\ge \gamma\,\underline{s}(Z')$, so $Z^\pi(x,a)\ge
\underline{r}(x,a)+\gamma\,\underline{s}(Z')$ a.s., implying
$\underline{z}^\pi(x,a)\ge
\underline{r}(x,a)+\gamma\,\underline{s}(Z')$.
Therefore
\[
\begin{aligned}
\underline{z}^\pi(x,a)=\underline{r}(x,a)+\gamma\,\underline{s}(Z')
=\underline{r}(x,a)+\gamma\min\bigl\{\underline{z}^\pi(x',\pi(x')):
\quad p(x'\mid x,a)>0\bigr\}.
\end{aligned}
\]

The proof is identical for the essential supremum.
\end{proof}

Proposition~\ref{prop:support_endpoints} shows that $\underline{z}^\pi(x,a)$ and $\overline{z}^\pi(x,a)$ are the fixed-point
of the support Bellman operators
$\underline{\mathcal I}^\pi,\overline{\mathcal I}^\pi$ on
$\mathbb R^{\mathcal X\times\mathcal A}$,
\begin{align*}
(\underline{\mathcal I}^\pi v)(x,a)&:=\underline r(x,a)+\gamma\min\{v(x',\pi(x')):p(x'\mid x,a)>0\},\\
(\overline{\mathcal I}^\pi v)(x,a)&:=\overline r(x,a)+\gamma\max\{v(x',\pi(x')):p(x'\mid x,a)>0\},
\end{align*}
which are the operators appearing in Proposition~\ref{prop:normalized-moment-iteration}.
Since taking a minimum or a maximum is
non-expansive for $\|\cdot\|_\infty$, both operators are $\gamma$-contractions,
so $\underline z^\pi$ and $\overline z^\pi$ are their unique fixed points and are
obtained by iterating them from any initial condition. This is the fixed-point
recursion used in Section~\ref{sec:moment-matching} to compute the normalization
constants $\zeta$ and $d$.

\subsection{Normalized moment propagation}
\label{app:normalized-moment-propagation}

In this section we provide the proof of Proposition~\ref{prop:normalized-moment-iteration}.

\begin{proof}
Let
\[
    \nu^{(0)}(x,a)=\delta_0
\]
and define
\[
    \nu^{(k+1)}
    :=
    \mathcal T^{\pi_k}\nu^{(k)}.
\]
Since the moment Bellman operator is the moment image of the
distributional Bellman operator, $S^{(k)}$ is the moment vector of
$\nu^{(k)}$. Let
\[
    Z^{(k)}(x,a)\sim\nu^{(k)}(x,a).
\]
Then
\begin{equation}
\label{eq:dist-iterates-normalization}
    Z^{(k+1)}(x,a)
    \overset{d}{=}
    R
    +
    \gamma
    Z^{(k)}
    \bigl(X',\pi_k(X')\bigr).
\end{equation}

By Proposition~\ref{prop:support_endpoints}, the support endpoints are
propagated exactly by the Bellman update. Since
$Z^{(0)}\equiv0$ and
$\underline z^{(0)}=\overline z^{(0)}=0$, applying the proposition
recursively to \eqref{eq:dist-iterates-normalization} gives
\[
    \underline z^{(k)}(x,a)
    =
    \operatorname*{ess\,inf}Z^{(k)}(x,a),
    \qquad
    \overline z^{(k)}(x,a)
    =
    \operatorname*{ess\,sup}Z^{(k)}(x,a)
\]
for every $k\ge0$. Hence
\[
    Z^{(k)}(x,a)
    \in
    \bigl[
        \underline z^{(k)}(x,a),
        \overline z^{(k)}(x,a)
    \bigr]
    \qquad\text{a.s.}
\]
and therefore, for $k\ge1$,
\[
    \widetilde Z^{(k)}(x,a)
    :=
    \frac{
        Z^{(k)}(x,a)-\zeta_k(x,a)
    }{
        d_k(x,a)
    }
    \in[-1,1]
    \qquad\text{a.s.},
\]
with $\widetilde Z^{(0)}\equiv0$.
The initialization has $d_0=0$, so this convention involves no division
by $d_0$; the positivity assumption on $d_k$ is used for $k\ge1$.
A zero-width return law is a Dirac measure and must be handled
separately, without normalization.

Substituting
\[
    Z^{(k)}
    \bigl(X',\pi_k(X')\bigr)
    =
    d_k\bigl(X',\pi_k(X')\bigr)
    \widetilde Z^{(k)}
    \bigl(X',\pi_k(X')\bigr)
    +
    \zeta_k\bigl(X',\pi_k(X')\bigr)
\]
into \eqref{eq:dist-iterates-normalization} and normalizing at
$(x,a)$ yields
\[
    \widetilde Z^{(k+1)}(x,a)
    \overset{d}{=}
    \widetilde R_k(x,a,R,X')
    +
    \kappa_k(x,a,X')
    \widetilde Z^{(k)}
    \bigl(X',\pi_k(X')\bigr).
\]
Taking the $i$th power, expanding with the binomial theorem, and
taking conditional expectations gives
\eqref{eq:normalized-moment-operator}. Thus, by induction,
$\widetilde S^{(k)}$ is the moment vector of
$\widetilde Z^{(k)}$ for every $k$. Since
$|\widetilde Z^{(k)}(x,a)|\le1$ almost surely,
\[
    \bigl|
        \widetilde S_i^{(k)}(x,a)
    \bigr|
    =
    \left|
        \E\left[
            \bigl(
                \widetilde Z^{(k)}(x,a)
            \bigr)^i
        \right]
    \right|
    \le1,
\]
which proves the first two claims.

For the convergence claim, suppose first that $\pi_k\equiv\pi$. By
Proposition~\ref{prop:support_endpoints}, the lower- and upper-support
Bellman operators are $\gamma$-contractions in
$\|\cdot\|_\infty$. Hence
\[
    \underline z^{(k)}
    \longrightarrow
    \underline z^\pi,
    \qquad
    \overline z^{(k)}
    \longrightarrow
    \overline z^\pi,
\]
and therefore
\[
    \zeta_k\longrightarrow\zeta^\pi,
    \qquad
    d_k\longrightarrow d^\pi.
\]
Since $d^\pi(x,a)>0$,
\[
    \kappa_k(x,a,x')
    \longrightarrow
    \gamma
    \frac{
        d^\pi\bigl(x',\pi(x')\bigr)
    }{
        d^\pi(x,a)
    }.
\]

Moreover, moment policy evaluation gives
\[
    S^{(k)}
    \longrightarrow
    S^\pi.
\]
For every $i\le m$,
\begin{equation}
\label{eq:normalized-moment-transform}
    \widetilde S_i^{(k)}(x,a)
    =
    \frac{1}{d_k(x,a)^i}
    \sum_{j=0}^i
    \binom{i}{j}
    \bigl(-\zeta_k(x,a)\bigr)^{i-j}
    S_j^{(k)}(x,a).
\end{equation}
The right-hand side is continuous in
$(S^{(k)},\zeta_k,d_k)$ whenever $d_k>0$, and hence
\[
    \widetilde S^{(k)}
    \longrightarrow
    \widetilde S^\pi.
\]

Finally, under the assumptions of
Proposition~\ref{prop:moment-vi}, its proof gives a finite
$K$ such that
\[
    \pi_k=\pi^\star,
    \qquad
    k\ge K.
\]
From iteration $K$ onward, both the support and moment recursions are
therefore fixed-policy recursions for $\pi^\star$. Assuming
$d^{\pi^\star}(x,a)>0$ for every $(x,a)$, applying the preceding
argument to this tail yields the claimed convergence with
$\pi^\star$ in place of $\pi$.
\end{proof}

\section{Proof of  \eqref{eq:generic w1 bound}}\label{app:proof_W1_from_moments}
In this section we will present the proof of \eqref{eq:generic w1 bound}. For completeness let us first present the version of Jackson's Theorem
we will use throughout the proof. Denote by $P_m$ the set of polynomials of degree at most $m$. 
\begin{definition}
    Let $f\in C([-1,1])$. Define
    $E_n(f):=\inf_{p\in P_n}\|f-p\|_\infty$, the best uniform
    approximation error of $f$ by polynomials of degree at most $n$.
\end{definition}

\begin{theorem}[Jackson's Theorem, Theorem 1.4 of \cite{Rivlin1990Chebyshev}]\label{thm:jackson for continuous}
If $f \in C([-1,1])$, then 
$$E_n(f ) \leq 6 \,\omega_f ([-1, 1 ]; \frac{1}{n} )$$
where, for  $\delta\ge 0$,
$\displaystyle{
\omega_f([-1,1];\delta)
:=\sup\Bigl\{\,|f(x)-f(y)|:\ x,y\in[-1,1],\ |x-y|\le \delta\,\Bigr\}}$
is the (uniform) modulus of continuity of $f$. 

\end{theorem}

\begin{proof}[Proof of \eqref{eq:generic w1 bound}]

We first take $[a,b]=[-1,1]$. We have that $
\int_{-1}^1 P\,d(\nu_0-\widehat{\nu}_0)=0$ for every polynomial $P\in P_m$. 
Since 
\[
    W_1(\nu_0, \widehat{\nu}_0) = \sup_{\varphi: \|\varphi\|_{\text{Lip}} \le 1} \int_{-1}^1 \varphi(x) \, d(\nu_0- \widehat{\nu}_0)(x) \;,
\]
for any test function $\varphi$ with $\mathrm{Lip}(\varphi)\le 1$ it holds that
\[
\int_{-1}^1 \varphi\,d(\nu_0-\widehat{\nu}_0)=\int_{-1}^1 (\varphi-P)\,d(\nu_0-\widehat{\nu}_0),
\]
and hence
\[
\begin{aligned}
\Big|\int_{-1}^1 \varphi\,d(\nu_0-\widehat{\nu}_0)\Big|
&\le \int_{-1}^1 |\varphi-P|\,d\nu_0+\int_{-1}^1 |\varphi-P|\,d\widehat{\nu}_0\\
&\le 2\|\varphi-P\|_\infty\;.
\end{aligned}
\]
Taking the infimum over $P\in P_m$ gives
\[
\Big|\int_{-1}^1 \varphi\,d(\nu_0-\widehat{\nu}_0)\Big|
\le 2\,E_m(\varphi) \;.
\]
Applying Theorem \ref{thm:jackson for continuous} and the fact that $\omega_\varphi([-1,1],\delta)\le \delta$ for a $1$-Lipschitz function $\varphi$, we obtain that 
$E_m(\varphi)\le \frac{6}{m}$, and therefore
\[
\Big|\int_{-1}^1 \varphi\,d(\nu_0-\widehat{\nu}_0)\Big|
\le 2E_m(\varphi)\le \frac{12}{m}.
\]
Taking the supremum over all $\varphi$ with $\mathrm{Lip}(\varphi)\le 1$ we obtain
$W_1(\nu_0,\widehat{\nu}_0)\le \frac{12}{m}$, which is the claim for $[a,b]=[-1,1]$.
For a general interval, let $T(x):=\frac{a+b}{2}+\frac{b-a}{2}x$ be the affine
bijection from $[-1,1]$ onto $[a,b]$. Matching of the first $m$ moments is
preserved by $T^{-1}$, and $W_1$ scales by the slope of an affine map, so
$W_1(\nu_0,\widehat\nu_0)=\frac{b-a}{2}\,W_1\bigl(T^{-1}_\#\nu_0,T^{-1}_\#\widehat\nu_0\bigr)\le\frac{b-a}{2}\cdot\frac{12}{m}=\frac{6(b-a)}{m}$.

\end{proof}

\section{Proofs of results of Section \ref{sec:max-entropy}}\label{app:proofs_max_entropy}
We first prove the following lemma. Let $f_0,\dots,f_m$ be functions
with $f_0\equiv1$, and define the corresponding exponential family $
    p_\beta(z)
    =
    \frac{
        \exp\left(
            \sum_{i=1}^{m}\beta_i f_i(z)
        \right)
    }{
        Z(\beta)
    }
$
where $
    Z(\beta)
    =
    \int_{-1}^{1}
    \exp\left(
        \sum_{i=1}^{m}\beta_i f_i(z)
    \right)\,dz$
    is the normalizing constant (the coefficient $\beta_0$ of $f_0=1$ is absorbed by the normalization).
\begin{lemma}\label{KL error bound}
Let $f=\log p$ and $\beta=(\beta_0,\dots,\beta_m) \in \mathbb{R}^{m+1}$. Denote $f_{\beta, m}(x)=\sum_{i=0}^m \beta_i f_i(x)$. Then 
$\displaystyle D_{\mathrm{KL}}(p\|p_\beta)\leq \frac{1}{2}\,e^{ \|f-f_{\beta, m}\|_\infty}\,\|f-f_{\beta,m}\|^2_{L^2(p)} \;.$
In particular
\begin{equation}\label{bound with infty error}
  D_{\mathrm{KL}}(p\|p_\beta)\leq \frac{1}{2}\,e^{ \|f-f_{\beta, m}\|_\infty}\,\|f-f_{\beta,m}\|^2_{\infty}  \;,
\end{equation}
and 
\begin{equation}\label{bound with L_2 error}
    D_{\mathrm{KL}}(p\|p_\beta)\leq \frac{1}{2}\,e^{ \|f-f_{\beta, m}\|_\infty}\,\|p\|_\infty\|f-f_{\beta,m}\|^2_{2}\;.
\end{equation}
\end{lemma}
For completeness, we restate and adapt the proof of the following
technical result, originally established by \cite{BarronSheu1991Approximation}.
{\small
\begin{equation*}
    D_{\mathrm{KL}}(p\|q) \le \frac{1}{2} e^{\|\log(p/q) - c\|_\infty} \int p(x) \left(\log \frac{p(x)}{q(x)} - c\right)^2dx .
\end{equation*}}

\begin{proof}
From the Taylor expansion of $e^z$ we have
$e^z - 1 - z \le \frac{z^2}{2} e^{z_{+}}$
for $-\infty < z < \infty$, where
$z_{+}=\max\{z,0\}$
and
$z_{-} = \max \{-z, 0\}$.
Let $f(x)=\log\!\left(p(x)/q(x)\right)-c$. Then
\begin{align*}
    \int p \log \frac{p}{q} &= \int p (e^{-f} - 1 + f) + 1 + c - e^c \\
    &\le \int p \frac{f^2 e^{(-f)_{+}}}{2} \\
    &\le \frac{1}{2} e^{\|f_{-}\|_\infty} \int p f^2,
\end{align*}
which yields the desired inequality.
\end{proof}

\begin{proof}[Proof of Lemma \ref{KL error bound}]

Observe that $$\log p -\log p_\beta=f-\sum_{i=1}^m \beta_i f_i +\log Z(\beta_1,\dots,\beta_m) \;.$$
Applying the previous result with $c=\beta_0+\log Z(\beta_1,...,\beta_m)$ yields
\begin{align}\label{KL}
    D_{\mathrm{KL}}(p\|p_\beta) &\le \frac{1}{2} e^{\|f - f_{\beta, m}\|_\infty} \|f - f_{\beta, m}\|_{L^2(p)}^2 \;. \nonumber
\end{align}
Since $p$ is a density,   
 \begin{equation}\label{bound with infty error app}
  D_{\mathrm{KL}}(p\|p_\beta)\leq \frac{1}{2}e^{ \|f-f_{\beta, m}\|_\infty}\|f-f_{\beta,m}\|^2_{\infty}  \end{equation}
and bounding the density $p$ by $\|p\|_\infty$ in the integral
gives a bound in terms of the squared Lebesgue $L^2$ distance
between $f$ and $f_{\beta,m}$:
\begin{equation}\label{bound with L_2 error app}
    D_{\mathrm{KL}}(p\|p_\beta)\leq \frac{1}{2}e^{ \|f-f_{\beta, m}\|_\infty}\|p\|_\infty\|f-f_{\beta,m}\|^2_{2} \;.
\end{equation}
\end{proof}

Now, we assume that $f_0,...,f_m$ form a basis of $P_m$. Next, we provide the proof of Theorem \ref{thm:maxent-smooth} for smooth
log-densities, relying on its best polynomial approximation
error. We will use the following version of Jackson's theorem.
\begin{theorem}[Theorem 1.9 of \cite{vonPetersdorffNotesJackson}]\label{thm:jackson ck}
Let $n,r$ be integers with $n \ge r-1 \ge 0$ and let $f\in C^r([-1,1])$. Then
{\small
\begin{equation}
\inf_{p\in P_n}\,\|f-p\|_\infty
\;\le\;
\left(\frac{\pi}{2}\right)^r\,
\frac{\bigl\|f^{(r)}\bigr\|_\infty}{(n+1)n\cdots (n-r+2)} \;. \nonumber
\end{equation}}
\end{theorem}

\begin{proof}[Proof of Theorem \ref{thm:maxent-smooth}]
Recall that we need to prove that if the true log-density $f = \log p$
satisfies $f \in C^r([-1,1])$ for some $r \ge 1$, with $m \ge 2r$,
then the MaxEnt reconstruction $p_{\lambda^\star}$ satisfies:
    \[
        D_{\mathrm{KL}}(p \| p_{\lambda^\star}) \le \frac{\pi^{2r}}{2}\;\exp\!\left( \frac{\pi^r \|f^{(r)}\|_\infty}{m^r} \right) \; \frac{\|f^{(r)}\|_\infty^2}{m^{2r}} \;.
    \]
    The MaxEnt density is the information projection of the true density on the exponential family \citep{BarronSheu1991Approximation}, which means
    $$D_{\mathrm{KL}}(p\|p_{\lambda^\star})\leq \inf_{\beta \in \mathbb{R}^{m+1}} D_{\mathrm{KL}}(p\|p_\beta) \;.$$
    Let $\Delta_m=\inf_{\beta\in \mathbb{R}^{m+1}}\|f-f_{\beta,m}\|_\infty$.
    From \eqref{bound with infty error app} we get 
    $$D_{\mathrm{KL}}(p\|p_{\lambda^\star})\leq \frac{1}{2} e^{\Delta_m} \Delta_m^2 \;.$$
    Since $1,f_1,\ldots,f_m$ form a basis of $P_m$, we have $\Delta_m=E_m(f)$. Using Theorem \ref{thm:jackson ck} with $n=m$ and the fact that $m\geq 2r$, we get
    $$\Delta_m\leq \pi^{r}\frac{\|f^{(r)}\|_\infty}{m^r} \;,$$
    which yields the desired inequality. 
\end{proof}
The following is a more refined result based on the Chebyshev expansion of the log-density. For the proof we adapt the analysis made in \citet{BarronSheu1991Approximation} with Legendre polynomials, to Chebyshev polynomials which leads to tighter bound using that Chebyshev polynomials are uniformly bounded in degree in $[-1,1]$. 
\begin{theorem}[Sobolev-type bounds, via Chebyshev expansion of $\log p$]
\label{thm:maxent-chebyshev}
Let $p$ be a density on $[-1,1]$, $f=\log p$, and let $p_{\lambda^\star}$ be the MaxEnt reconstruction of $p$ from its first $m$
Chebyshev moments. Then:
\begin{enumerate}
    \item
    If $f'\in L^2([-1,1])$, then
    \[
        D_{\mathrm{KL}}
        \left(
            p\,\|\,p_{\lambda^\star}
        \right)
        \le
        \frac{\|p\|_\infty}{2}
        \exp\left(
            \frac{\|f'\|_2}{\sqrt{m}}
        \right)
        \frac{
            \|f'\|_2^2
        }{
            m^2
        }.
    \]

    \item
    If $f^{(m)}\in L^2([-1,1])$ for $m\ge 2$, then
    \[
        D_{\mathrm{KL}}
        \left(
            p\,\|\,p_{\lambda^\star}
        \right)
        \le
        \frac{\|p\|_\infty}{2}
        \exp\left(
            \frac{
                \|f^{(m)}\|_2
            }{
                m^{m/2}
            }
        \right)
        \frac{
            \|f^{(m)}\|_2^2
        }{
            m^m
        }.
    \]
\end{enumerate}
\end{theorem}

Before being able to provide the proof, the one of Theorem
\ref{thm:maxent-chebyshev}, we need to derive some properties of Chebyshev
polynomials.

\subsection{Derivation of normalizing constants and error bounds for Chebyshev constraints}
\label{app:cheb-approximation}

Let $T_k(x)$ denote the Chebyshev polynomials of the first kind. We
define the normalized Chebyshev polynomials $\phi_k(x)$,
which are orthonormal with respect to the weight function $w(x) =
(1-x^2)^{-1/2}$ on $[-1, 1]$. For $k \ge 1$, define
\begin{equation}
    \phi_k(x) = \sqrt{\frac{2}{\pi}} T_k(x) \;.\nonumber
\end{equation}
Note that for $k=0$, the normalization is $\sqrt{1/\pi}$. 
The family of $r$-th derivatives, $\{\phi_k^{(r)}(x) : k \ge r\}$, is
orthogonal with respect to the  weight function
\(w_r(x) = (1-x^2)^{r - 1/2} \)

We need to compute the normalizing constant for these derivatives,
denoted as $C_k(r)^2$:
\begin{equation*}
    C_k(r)^2 = \int_{-1}^{1} \left[ \frac{d^r}{dx^r} \phi_k(x) \right]^2 (1-x^2)^{r - 1/2} \, dx \;.
\end{equation*}
Next we will use classical arguments that can be found in Chapter 22
of \cite{abramowitz1964handbook}. The derivatives of Chebyshev
polynomials relate to Gegenbauer (Ultraspherical) polynomials
$C_n^{(\lambda)}(x)$.  The derivative of a Chebyshev polynomial
$T_k(x)$ satisfies
\[ \frac{d}{dx} T_k(x) = k U_{k-1}(x) \;, \]
where $U_k$ is the $k$-th Chebyshev polynomial of the second kind.
Now, the Chebyshev polynomial of the second kind is identically the
Gegenbauer polynomial with $\lambda=1$ (i.e., $U_{n} \equiv
C_{n}^{(1)}$). Consequently, we have:
\begin{equation}
    \frac{d}{dx} T_k(x) = k \,C_{k-1}^{(1)}(x) \;.\nonumber
\end{equation}
To obtain higher derivatives, we use the general differentiation rule
for Gegenbauer polynomials
\begin{equation}
    \frac{d}{dx} C_n^{(\lambda)}(x) = 2\lambda C_{n-1}^{(\lambda+1)}(x) \;. \nonumber
\end{equation}
Applying this rule $r-1$ further times yields the general formula
\begin{equation}
    \frac{d^r}{dx^r} T_k(x) = k \, 2^{r-1} (r-1)! \, C_{k-r}^{(r)}(x) \;. \nonumber
\end{equation}
Substituting the definition of $\phi_k(x)$ and the derivative formula
into the norm integral yields
{\small
\begin{align*}
    C_k(r)^2 &= \frac{2}{\pi} \int_{-1}^{1} \left[ k \, 2^{r-1} (r-1)!\,
      C_{k-r}^{(r)}(x) \right]^2 (1-x^2)^{r - 1/2} \, dx \\
          &= \frac{2}{\pi} \left[ k \, 2^{r-1} (r-1)! \right]^2 \\
          &\quad\times \underbrace{\int_{-1}^{1} [C_{k-r}^{(r)}(x)]^2
      (1-x^2)^{r - 1/2} \, dx}_{\|C_{k-r}^{(r)}\|_{w_r}^2} .
\end{align*}}

Now use the standard norm formula for Gegenbauer polynomials
$C_n^{(\lambda)}$, with $\lambda=r$ and $n=k-r$ to obtain
\begin{equation}
    \|C_{k-r}^{(r)}\|_{w_r}^2 = \frac{\pi \, 2^{1-2r} \, \Gamma(k+r)}{(k-r)! \, k \, [\Gamma(r)]^2} \;. \nonumber
\end{equation}
Using $\Gamma(r)=(r-1)!$ and simplifying gives
\begin{align*}
    C_k(r)^2 &= \frac{2}{\pi} \left( k^2 2^{2r-2} [\Gamma(r)]^2 \right)
      \left( \frac{\pi 2^{1-2r} \Gamma(k+r)}{(k-r)! \, k \, [\Gamma(r)]^2} \right)\\
          &= k \frac{\Gamma(k+r)}{(k-r)!} = k \frac{(k+r-1)!}{(k-r)!} \, .
\end{align*}

\subsubsection{$L^2$ error bound derivation}
Let $f$ be an $r$-times differentiable function on $[-1,1]$ such that $f^{(r)}\in L^2([-1,1])$, and let $m\geq r$. Let
$(\beta_k)$ be the coefficients of $f$ in the basis $(\phi_k)_{k \geq
  0}$. We approximate $f$ by the truncated series $f_m(x) =
\sum_{k=0}^m \beta_k \phi_k(x)$. The squared error norm in the weighted space $L^2_w$ satisfies
Parseval's identity:
\begin{equation}
    \|f - f_m\|_{2,w}^2 = \sum_{k=m+1}^{\infty} \beta_k^2 \;. \nonumber
\end{equation}
We relate this to the weighted Sobolev semi-norm $\|f^{(r)}\|_{2, w_r}^2 = \sum_{k=r}^\infty C_k(r)^2 \beta_k^2$,
using the monotonicity of $C_k(r)^2$:
\begin{align*}
    \|f - f_m\|_{2,w}^2 &= \sum_{k=m+1}^{\infty} \frac{1}{C_k(r)^2} (C_k(r)^2 \beta_k^2) \\
    &\le \frac{1}{C_{m+1}(r)^2} \sum_{k=m+1}^{\infty} C_k(r)^2 \beta_k^2 \\
    &\le \frac{1}{C_{m+1}(r)^2} \sum_{k=r}^{\infty} C_k(r)^2 \beta_k^2\\
    &= \frac{1}{C_{m+1}(r)^2} \|f^{(r)}\|_{2, w_r}^2\\
    & \le \frac{1}{C_{m+1}(r)^2} \|f^{(r)}\|_{2}^2 \;.
\end{align*}
As $w(x) = (1-x^2)^{-1/2} \ge 1$ for $x \in (-1, 1)$, the weighted
norm upper bounds the standard norm:
\[ \|f - f_m\|_{L^2} \le \|f - f_m\|_{2,w} \;. \]
Finally 
\begin{equation}\label{eq:l2 error cheb}
    \|f - f_m\|_{L^2}^2 \le \frac{1}{C_{m+1}(r)^2} \|f^{(r)}\|_{2}^2 .
\end{equation}

\subsubsection{$L^\infty$ error bound derivation}
We bound the uniform error $|f(x) - f_m(x)|$. Using the Cauchy-Schwarz
inequality on the tail of the series:
\begin{align*}
    |f(x) - f_m(x)| &= \left| \sum_{k=m+1}^{\infty} \beta_k \phi_k(x) \right| \\
    &\le \left( \sum_{k=m+1}^{\infty} \frac{\phi_k^2(x)}{C_k(r)^2} \right)^{1/2}\\
    &\qquad\times \left( \sum_{k=m+1}^{\infty} C_k(r)^2 \beta_k^2 \right)^{1/2} .
\end{align*}
The orthonormal Chebyshev polynomials are uniformly bounded
in degree on $[-1,1]$:
\begin{equation}
    |\phi_k(x)| = \sqrt{\frac{2}{\pi}} |T_k(x)| \le \sqrt{\frac{2}{\pi}}\le 1 \;. \nonumber
\end{equation}
Using this bound yields
\begin{align*}
    \|f - f_m\|_\infty &\le  \left( \sum_{k=m+1}^{\infty} \frac{1}{C_k(r)^2} \right)^{1/2} \|f^{(r)}\|_{2, w_r} \;.
\end{align*}
Denoting 
$$S_m(r) = \left( \sum_{k=m+1}^{\infty} \frac{1}{C_k(r)^2} \right)^{1/2} ,$$
and using that $w_r(x)\le 1$, for all $x \in [-1,1]$, finally leads to 
\begin{equation}\label{eq:infty error cheb}
    \|f - f_m\|_\infty \le S_m(r) \|f^{(r)}\|_{2} \; .
\end{equation}

\subsection{Proof of Theorem \ref{thm:maxent-chebyshev}}\label{app:proofs_chebBounds}
We can now prove Theorem~\ref{thm:maxent-chebyshev}.

\begin{proof}[Proof of Theorem \ref{thm:maxent-chebyshev}]
Set $f_0\equiv1$ and $f_i=T_i$ for $i=1,\ldots,m$ in the generic
polynomial parameterization above, and write $f=\log p$, where
$p$ is the target density.
\begin{enumerate}
     \item We need to prove that if  $f' \in L^2([-1,1])$, then:
        \[
         D_{\mathrm{KL}}(p \| p_{\lambda^\star}) \le \frac{\|p\|_\infty}{2} \exp\left( \frac{\|f'\|_2}{\sqrt{m}} \right) \frac{\|f'\|_2^2}{m^2} \; .
        \]
Recall that one of the consequences of Lemma \ref{KL error bound} is
that
$$D_{\mathrm{KL}}(p\|p_\beta)\leq \frac{1}{2}e^{ \|f-f_{\beta, m}\|_\infty}\|p\|_\infty\|f-f_{\beta,m}\|^2_{L^2} \;.$$
Therefore 
{\small
\[
\begin{aligned}
D_{\mathrm{KL}}(p \| p_{\lambda^\star})\le \inf_{\beta \in \mathbb{R}^{m+1}}\tfrac{1}{2}
&e^{ \|f-f_{\beta, m}\|_\infty}\|p\|_\infty\\
&\times\|f-f_{\beta,m}\|^2_{L^2} \;.
\end{aligned}
\]}
Let $f_m$ be the truncated orthonormal Chebyshev expansion defined in
Appendix~\ref{app:cheb-approximation}. Since $f_m\in P_m$, choose
$\beta$ so that $f_{\beta,m}=f_m$; its coordinates in the basis
$(1,T_1,\ldots,T_m)$ need not equal the orthonormal expansion coefficients.
Applying \eqref{eq:l2 error cheb} and \eqref{eq:infty error cheb}
with $r=1$ gives
\begin{equation}\label{eq:r=1}
 D_{\mathrm{KL}}(p\|p_{\lambda^\star}) \le \frac{\|p\|_\infty}{2} \exp\left( S_m(1) \|f'\|_{2} \right) \frac{\|f'\|_{2}^2}{C_{m+1}(1)^2}  \; .
\end{equation}
The general normalizing constant for the $r$-th derivative is given by
$C_k(r)^2 = k \frac{(k+r-1)!}{(k-r)!}$. Setting $r=1$, this simplifies
to:
\begin{equation*}
    C_k(1)^2 = k \frac{k!}{(k-1)!} = k \cdot k = k^2.
\end{equation*}

We have $S_m(1) = \left( \sum_{k=m+1}^{\infty} C_k(1)^{-2} \right)^{1/2}$. Substituting $C_k(1)^2 = k^2$:
\begin{equation*}
    S_m(1) = \left( \sum_{k=m+1}^{\infty} \frac{1}{k^2} \right)^{1/2}.
\end{equation*}
Using the integral bound $\sum_{k=m+1}^\infty k^{-2} < \int_m^\infty
x^{-2} \, dx = \frac{1}{m}$, we obtain:
\begin{equation*}
    S_m(1) < \frac{1}{\sqrt{m}}\;.
\end{equation*}

Substituting these values in equation (\ref{eq:r=1}) we get
$$D_{\mathrm{KL}}(p \| p_{\lambda^\star}) \le \frac{\|p\|_\infty}{2} \exp\left( \frac{\|f'\|_2}{\sqrt{m}} \right) \frac{\|f'\|_2^2}{m^2}$$
as desired.
\item We need to prove that if $f^{(m)} \in L^2([-1,1])$, then:
        {\small\[
    D_{\mathrm{KL}}(p\|p_{\lambda^\star}) \le \frac{\|p \|_\infty}{2} \exp\left( \frac{\|f^{(m)}\|_2}{m^{\frac{m}{2}}}  \right) \frac{\|f^{(m)}\|_2^2}{m^{m}}\;.\]}
    In the same way as for the first item, we get
{\small
\begin{equation}\label{eq:r=m}
D_{\mathrm{KL}}(p\|p_{\lambda^\star}) \le \frac{\|p\|_\infty}{2} \exp\left( S_m(m) \|f^{(m)}\|_{2} \right) \frac{\|f^{(m)}\|_{2}^2}{C_{m+1}(m)^2} \; .
\end{equation}}
Note that when $r=m$, $C_{m+1}(m)^2= (m+1)(2m)!> m^{m}$.
Also recall $C_k(r)^2 = k \frac{(k+r-1)!}{(k-r)!}$. Thus, for $k\ge r$,
\[
C_k(r)^2
= k^2\prod_{j=1}^{r-1}(k^2-j^2)
= k^{2r}\prod_{j=1}^{r-1}\left(1-\frac{j^2}{k^2}\right) \; .
\]
If $k\ge r$, then for each $j$ we have $1-\frac{j^2}{k^2}\ge 1-\frac{j^2}{r^2}$, hence
\[
C_k(r)^2 \ge k^{2r}\prod_{j=1}^{r-1}\left(1-\frac{j^2}{r^2}\right) \; .
\]
The product has the closed form
\[
\prod_{j=1}^{r-1}\left(1-\frac{j^2}{r^2}\right)
=\frac{(2r-1)!}{r^{2r-1}},
\]
then
\[
C_k(r)^2 \ge \frac{(2r-1)!}{r^{2r-1}}\,k^{2r}\qquad (k\ge r)\;.
\]
Now set $r=m$. Then
{\small
\begin{align*}
S_m(m)^2
=\sum_{k=m+1}^{\infty}\frac{1}{C_k(m)^2}
&\le \frac{m^{2m-1}}{(2m-1)!}\sum_{k=m+1}^{\infty}\frac{1}{k^{2m}}\\
&\le \frac{m^{2m-1}}{(2m-1)!}\int_m^{\infty}x^{-2m}\,dx \\
&= \frac{1}{(2m-1)!(2m-1)}.\\
&< \frac{1}{m^m} \; .
\end{align*}}

Combining these bounds yields the desired upper bound.
\end{enumerate}
\end{proof}

\section{Proofs of the results of Section \ref{sec:finite-sample}}
\label{app:cheb-cramer-proof}

Throughout this section we work in the setting of
Section~\ref{sec:finite-sample}: rewards $r(x)\in[0,1]$, transition kernel
$p^\pi$ and Markov operator $P^\pi$, $(P^\pi v)(x)=\sum_{x'}p^\pi(x'\mid x)v(x')$.
Write $P:=P^\pi$, and let $\widehat P:=\widehat P^\pi$ be
the empirical kernel of the single batch $\{X_k^x\}$,
\[
\widehat P(x'\mid x):=\frac1n\sum_{k=1}^n\mathbf 1\{X_k^x=x'\},
\qquad
(\widehat P\eta)(x):=\sum_{x'}\widehat P(x'\mid x)\,\eta(x')
=\frac1n\sum_{k=1}^n\eta(X_k^x),
\]
for any family $\eta=(\eta(x'))_{x'\in\mathcal X}$ of probability measures on $[-1,1]$,
and similarly $(P\eta)(x):=\sum_{x'}p^\pi(x'\mid x)\eta(x')$.
\subsection{Proof of Theorem~\ref{thm:cheb-cramer-geometry}}

For a probability measure $p$ on $[-1,1]$, recall that
$\widetilde p=(\arccos)_\#p$, and write
\[
F_p(\theta):=\widetilde p([0,\theta]),
\qquad \theta\in[0,\pi],
\]
for the distribution function denoted $F_{\widetilde p}$ in Section~\ref{sec:finite-sample}.
For probability measures $p,q$ recall
\[
d_\theta(p,q)
:=\|F_p-F_q\|_{L^2([0,\pi])}.
\]

\begin{lemma}
\label{lem:cheb-cramer}
For every $j\ge1$,
\begin{equation}
\label{eq:cheb-sine-coeff}
\E_p[T_j]-\E_q[T_j]
=
j\int_0^\pi(F_p(u)-F_q(u))\sin(ju)\,du,
\end{equation}
and consequently
\begin{equation}
\label{eq:parseval-cheb-app}
\sum_{j=1}^{\infty}
\frac{(\E_p[T_j]-\E_q[T_j])^2}{j^2}
=
\frac\pi2 d_\theta(p,q)^2.
\end{equation}
\end{lemma}

\begin{proof}
Let $X\sim p$ and $\Theta:=\arccos X$. Using the identity $T_j(\cos y) = \cos ( jy), y \in \mathbb{R} $ we get 
$T_j(X)=\cos(j\Theta)$ and, for every $\theta\in[0,\pi]$,
\[
\cos(j\theta)
=
\cos(j\pi)
+j\int_0^\pi \mathbf 1\{\theta\le u\}\sin(ju)\,du,
\]
taking expectations gives
\begin{align*}
\E_p[T_j]
&=
\cos(j\pi)
+j\int_0^\pi \Pr(\Theta\le u)\sin(ju)\,du\\
&=
\cos(j\pi)
+j\int_0^\pi F_p(u)\sin(ju)\,du.
\end{align*}
The exchange of expectation and integration is justified by Fubini since
\[
\E\int_0^\pi
\bigl|\mathbf1\{\Theta\le u\}\sin(ju)\bigr|\,du
\le\pi.
\]
Subtracting the corresponding identity for $q$ proves
\eqref{eq:cheb-sine-coeff}. The functions
$\{\sqrt{2/\pi}\sin(j\,\cdot)\}_{j\ge1}$ form an orthonormal basis of
$L^2([0,\pi])$; hence Parseval's identity yields
\eqref{eq:parseval-cheb-app}. 
\end{proof}

In particular, for every integer $M\ge1$,
\begin{equation}
\label{eq:finite-cheb-dtheta-app}
\sum_{j=1}^{M}
\frac{(\E_p[T_j]-\E_q[T_j])^2}{j^2}
\le
\frac\pi2 d_\theta(p,q)^2.
\end{equation}
Recall $
\alpha(x):=(1-\gamma)(2r(x)-1),
\qquad
b_x(y):=\alpha(x)+\gamma y.
$

\begin{lemma}
\label{lem:dtheta-contraction}
For every state $x$ and probability measures $p,q$ on $[-1,1]$,
\[
d_\theta((b_x)_\#p,(b_x)_\#q)
\le\gamma^{1/4}d_\theta(p,q).
\]
\end{lemma}

\begin{proof}
Fix $x$ and write $\alpha:=\alpha(x)$. Since $r(x)\in[0,1]$,
$|\alpha|\le1-\gamma$, so $b_x([-1,1])\subseteq[-1,1]$. We first want to identify $\arccos_\#(b_x)_\#p$. If $X\sim p$ and $\Theta=\arccos X$, then
$\arccos b_x(X)=\arccos(\alpha+\gamma\cos\Theta)$. Define
\[
\psi(\theta):=\arccos(\alpha+\gamma\cos\theta),
\qquad \theta\in[0,\pi].
\]
Then
$\arccos_\#(b_x)_\#p=\psi_\#\widetilde p$.

The map $\theta\mapsto\alpha+\gamma\cos\theta$ is strictly decreasing
on $[0,\pi]$, while $\arccos$ is strictly decreasing on $[-1,1]$; their
composition $\psi$ is therefore continuous and strictly increasing. For
$\theta\in(0,\pi)$ we also have
$|\alpha+\gamma\cos\theta|<1$, so
\[
\psi'(\theta)
=
\frac{\gamma\sin\theta}
{\sqrt{1-(\alpha+\gamma\cos\theta)^2}}.
\]
We claim $\psi'(\theta)^2\le\gamma$. With $c=\cos\theta$, this is
equivalent to
\[
h(c):=(\alpha+\gamma c)^2+\gamma(1-c^2)\le1.
\]
Since
\[
h(c)=\alpha^2+\gamma+2\alpha\gamma c-\gamma(1-\gamma)c^2
\]
is concave, its maximizer is
$c^\star=\alpha/(1-\gamma)\in[-1,1]$, and
\[
h(c^\star)
=
\gamma+\frac{\alpha^2}{1-\gamma}
\le\gamma+(1-\gamma)=1.
\]
Thus $0\le\psi'\le\sqrt\gamma$ on $(0,\pi)$. In particular $\psi$ is
Lipschitz and therefore absolutely continuous.

Because $\psi$ is increasing, for
$y\in[\psi(0),\psi(\pi)]$,
\[
F_{(b_x)_\#p}(y)=(\psi_\#\widetilde p)([0,y])=F_p(\psi^{-1}(y)),
\qquad
F_{(b_x)_\#q}(y)=(\psi_\#\widetilde q)([0,y])=F_q(\psi^{-1}(y)),
\]
and the two distribution functions coincide outside this interval. Therefore the
change of variables $y=\psi(\theta)$ gives
\begin{align*}
d_\theta((b_x)_\#p,(b_x)_\#q)^2
&=
\int_0^\pi(F_p(\theta)-F_q(\theta))^2\psi'(\theta)\,d\theta\\
&\le
\sqrt\gamma\,d_\theta(p,q)^2.
\end{align*}
Taking square roots proves the claim.
\end{proof}

We also use convexity along mixtures. If $w_k\ge0$ and
$\sum_k w_k=1$, then linearity of CDFs and the triangle inequality in
$L^2$ give
\begin{equation}
\label{eq:dtheta-mixture}
d_\theta\left(\sum_k w_kp_k,\sum_k w_kq_k\right)
\le
\sum_k w_k d_\theta(p_k,q_k).
\end{equation}

Consequently, for the normalized Bellman operator introduced in
Section~\ref{sec:finite-sample},
\begin{equation}
\label{eq:full-bellman-dtheta-app}
\overline d_\theta(\widetilde{\mathcal T}^\pi\eta,\widetilde{\mathcal T}^\pi\xi)
\le
\gamma^{1/4}\overline d_\theta(\eta,\xi).
\end{equation}
Indeed, apply Lemma~\ref{lem:dtheta-contraction} after the mixture bound
\eqref{eq:dtheta-mixture} and then take the maximum over states. Together
with Lemma~\ref{lem:cheb-cramer}, this proves
Theorem~\ref{thm:cheb-cramer-geometry}. The same argument applies verbatim
to the empirical kernel $\widehat P$ in place of $P$.

\subsection{Proof of Theorem \ref{thm:variance_chebyshev}}

\paragraph{Step 1: the moment iterates represent genuine distributions.}
For every realization of the batch, define the normalized empirical distributional iterates
\begin{equation}\label{oldeq:emp_iter}
\widehat\eta^{(\ell+1)}(x)
:=(b_x)_\#(\widehat P\widehat\eta^{(\ell)})(x)
=(b_x)_\#\left(\frac1n\sum_{k=1}^n\widehat\eta^{(\ell)}(X_k^x)\right),
\qquad \widehat\eta^{(0)}(x):=\delta_0,
\end{equation}
and likewise the exact iterates
\begin{equation}\label{oldeq:exact_iter}
\eta^{(\ell+1)}(x):=(b_x)_\#(P\eta^{(\ell)})(x),\qquad
\eta^{(0)}(x):=\delta_0.
\end{equation}
By induction on $\ell$, the $j$th moment of $\widehat\eta^{(\ell)}(x)$ is exactly the $\widehat\mu_j^{(\ell)}(x)$ produced by \eqref{eq:empirical-moment-iteration}: this holds at $\ell=0$ because $\delta_0$ has vanishing moments, and if it holds at iteration $\ell$, then
\begin{align*}
\int_{-1}^1y^j\,d\widehat\eta^{(\ell+1)}(x)(y)
&=\frac1n\sum_{k=1}^n\int_{-1}^1(\alpha(x)+\gamma y)^j\,d\widehat\eta^{(\ell)}(X_k^x)(y)\\
&=\sum_{i=0}^j\binom ji\alpha(x)^{j-i}\gamma^i\frac1n
\sum_{k=1}^n\widehat\mu_i^{(\ell)}(X_k^x).
\end{align*}
Thus the moment vector computed by the algorithm is always feasible, and, since $\widehat c_{1:m}^{(\ell)}(x)$ is the fixed change of basis of $(1,\widehat\mu_1^{(\ell)}(x),\ldots,\widehat\mu_m^{(\ell)}(x))$,
\[
\widehat c_j^{(\ell)}(x)=\int_{-1}^1T_j(y)\,d\widehat\eta^{(\ell)}(x)(y).
\]
Recursion \eqref{oldeq:emp_iter} is the normalized form of the distributional Bellman update defined in (1), applied to the empirical MDP $\widehat{\mathcal M}:=(\mathcal X,\widehat P,r,\gamma)$, i.e. with $\widehat P$ in place of $P$ followed by the normalization $z\mapsto2(1-\gamma)z-1$. Finally, the normalized return law $\eta^\pi(x)$, i.e. the law of $Y^\pi(x)$, satisfies the distributional Bellman equation
\begin{equation}\label{oldeq:true_bellman}
\eta^\pi(x)=(b_x)_\#(P\eta^\pi)(x),\qquad x\in\mathcal X.
\end{equation}

\paragraph{Step 2: the empirical CDF Bellman operator.}
Write
\[
F_x(\theta):=F_{\eta^\pi(x)}(\theta),\qquad
\widehat F_x^{(\ell)}(\theta):=F_{\widehat\eta^{(\ell)}(x)}(\theta),
\qquad \theta\in[0,\pi],
\]
using the transformed distribution functions defined in Appendix E.1. For each state, set
\[
\psi_x(\theta):=\arccos(\alpha(x)+\gamma\cos\theta),
\qquad
I_x:=[\psi_x(0),\psi_x(\pi)].
\]
As shown in the proof of Lemma~\ref{lem:dtheta-contraction}, $\psi_x$ is continuous, strictly increasing, and absolutely continuous, with $0\leq\psi_x'\leq\sqrt\gamma$ on $(0,\pi)$. For a family $G=(G_x)_{x\in\mathcal X}$ of distribution functions on $[0,\pi]$, define its empirical Bellman update by
\begin{equation}\label{eq:variance_cdf_operator}
(\widehat{\mathcal B}G)_x(\theta)
=
\begin{cases}
0,&\theta<\psi_x(0),\\[2pt]
\displaystyle\sum_{x'}\widehat P(x'\mid x)
G_{x'}(\psi_x^{-1}(\theta)),&\theta\in I_x,\\[4pt]
1,&\theta>\psi_x(\pi).
\end{cases}
\end{equation}
The middle branch also applies at both endpoints of $I_x$, so this formula allows atoms, including endpoint atoms. Let $\mathcal B$ denote the same operator with $P$ in place of $\widehat P$. Equations~\ref{oldeq:emp_iter} and \ref{oldeq:true_bellman} give
\[
\widehat F^{(\ell+1)}=\widehat{\mathcal B}\widehat F^{(\ell)},
\qquad \mathcal B F=F.
\]

For a bounded measurable function family $u=(u_x)_{x\in\mathcal X}$, define the linear part of $\widehat{\mathcal B}$ by
\begin{equation}\label{eq:variance_linear_operator}
(Ku)_x(\theta):=
\begin{cases}
\displaystyle\sum_{x'}\widehat P(x'\mid x)
u_{x'}(\psi_x^{-1}(\theta)),&\theta\in I_x,\\[4pt]
0,&\theta\notin I_x.
\end{cases}
\end{equation}
The constant branch of $\widehat{\mathcal B}$ cancels when two updates are subtracted, so
\[
\widehat{\mathcal B}G-\widehat{\mathcal B}G'=K(G-G').
\]
The operator $K$ is positive: it preserves pointwise inequalities. If $\mathbf 1$ denotes the constant-one family, then $K\mathbf 1\leq\mathbf 1$, and therefore $K^k\mathbf 1\leq\mathbf 1$ for every $k\geq0$. At each $(x,\theta)$, $K^k$ is integration against a nonnegative measure of total mass at most one. Consequently, Cauchy--Schwarz gives
\begin{equation}\label{eq:variance_submarkov_jensen}
(K^ku)^2\leq(K^k\mathbf 1)K^k(u^2)\leq K^k(u^2),
\qquad k\geq0,
\end{equation}
where squares and inequalities are pointwise.

For such families, write
\[
\|u\|_{\infty,2}
:=
\max_{x\in\mathcal X}\left(\int_0^\pi|u_x(\theta)|^2\,d\theta\right)^{1/2}.
\]
The change of variables used in Lemma~\ref{lem:dtheta-contraction} also proves contraction for the linear operator on arbitrary function differences. Indeed,
\begin{align*}
\int_0^\pi|(Ku)_x(\theta)|^2\,d\theta
&=\int_0^\pi
\left|\sum_{x'}\widehat P(x'\mid x)u_{x'}(s)\right|^2
\psi_x'(s)\,ds\\
&\leq\sqrt\gamma\sum_{x'}\widehat P(x'\mid x)
\int_0^\pi|u_{x'}(s)|^2\,ds\\
&\leq\sqrt\gamma\,\|u\|_{\infty,2}^2.
\end{align*}
Here the first inequality uses Jensen's inequality and $\psi_x'\leq\sqrt\gamma$. Taking square roots and the maximum over states yields
\begin{equation}\label{eq:variance_K_contraction}
\|Ku\|_{\infty,2}\leq\gamma^{1/4}\|u\|_{\infty,2}.
\end{equation}

\paragraph{Step 3: uniform empirical-Bernstein concentration at the true CDF.}
Define the one-step residual
\[
\xi:=\widehat{\mathcal B}F-F
=\widehat{\mathcal B}F-\mathcal B F.
\]
For each state and threshold, let
\begin{equation}\label{eq:variance_empirical_variance}
v_x(\theta):=
\begin{cases}
\displaystyle\operatorname{Var}_{X'\sim\widehat P(\cdot\mid x)}
\left(F_{X'}(\psi_x^{-1}(\theta))\right),&\theta\in I_x,\\[4pt]
0,&\theta\notin I_x.
\end{cases}
\end{equation}
This is the variance under the empirical probability measure, with denominator $n$. We will construct one event $\mathcal E$ of probability at least $1-\delta$ on which
\begin{equation}\label{eq:variance_uniform_concentration}
|\xi_x(\theta)|
\leq 2\sqrt{\frac{\ell_{n,\delta}}{n}}\sqrt{v_x(\theta)}
+10\frac{\ell_{n,\delta}}{n},
\qquad x\in\mathcal X,\quad \theta\in[0,\pi].
\end{equation}

We use the scalar empirical-Bernstein inequality of \citet[Theorem~4]{maurer2009empirical}. If $Z_1,\ldots,Z_n$ are i.i.d.\ in $[0,1]$, $n\geq2$,
\[
\overline Z:=\frac1n\sum_{k=1}^nZ_k,\qquad
V_n:=\frac1{n-1}\sum_{k=1}^n(Z_k-\overline Z)^2,
\]
then, for every $\beta\in(0,1)$, with probability at least $1-\beta$,
\begin{equation}\label{eq:variance_scalar_bernstein}
\mathbb E Z_1-\overline Z
\leq \sqrt{\frac{2V_n\log(2/\beta)}{n}}
+\frac{7\log(2/\beta)}{3(n-1)}.
\end{equation}
Here $V_n$ is the usual unbiased sample variance, with denominator $n-1$. Applying the same inequality to the sample $(1-Z_k)_{k=1}^n$ gives the opposite one-sided deviation.

To make this bound simultaneous over all thresholds, for $s\in[0,\pi]$ define the rounded function
\[
g_s(x'):=\frac{\lfloor nF_{x'}(s)\rfloor}{n},\qquad x'\in\mathcal X.
\]
Then $|F_{x'}(s)-g_s(x')|\leq1/n$ for every $x'$ and $s$. Consider the set
\[
\mathcal G:=\{g_s:s\in[0,\pi]\}
\]
of rounded functions. Each $g_s$ is determined by the integer vector
\[
\bigl(ng_s(x')\bigr)_{x'\in\mathcal X}
=\bigl(\lfloor nF_{x'}(s)\rfloor\bigr)_{x'\in\mathcal X},
\]
whose coordinates belong to $\{0,\ldots,n\}$. Since each $F_{x'}$ is nondecreasing, increasing $s$ can only increase these coordinates. Thus, if $s<t$ and $g_s\neq g_t$, at least one coordinate increases by at least one, while none decreases. Consequently,
\[
\sum_{x'\in\mathcal X}ng_t(x')\geq\sum_{x'\in\mathcal X}ng_s(x')+1.
\]
Therefore, distinct functions in $\mathcal G$ have distinct coordinate sums. These sums are integers between $0$ and $n|\mathcal X|$, so
\[
|\mathcal G|\leq n|\mathcal X|+1.
\]
Both $F$ and $\mathcal G$ are determined by the true model and the fixed policy, independently of the batch.

For every $g\in\mathcal G$ and every state $x$, apply \eqref{eq:variance_scalar_bernstein} to the i.i.d.\ samples $(g(X_k^x))_{k=1}^n$ and $(1-g(X_k^x))_{k=1}^n$. For the first sample,
\[
\overline Z=\frac1n\sum_{k=1}^n g(X_k^x)
=\sum_{x'}\widehat P(x'\mid x)g(x'),
\]
and
\begin{align*}
V_n
&=\frac1{n-1}\sum_{k=1}^n\bigl(g(X_k^x)-\overline Z\bigr)^2\\
&=\frac{n}{n-1}\left[\sum_{x'}\widehat P(x'\mid x)g(x')^2
-\left(\sum_{x'}\widehat P(x'\mid x)g(x')\right)^2\right]\\
&=\frac{n}{n-1}\operatorname{Var}_{X'\sim\widehat P(\cdot\mid x)}\bigl(g(X')\bigr).
\end{align*}
 The second sample has the same sample variance. We use
\[
\beta:=\frac{\delta}{2|\mathcal X|(n|\mathcal X|+1)},\qquad
\log(2/\beta)=\ell_{n,\delta}.
\]
A union bound gives an event $\mathcal E$ of probability at least $1-\delta$ on which, simultaneously for every state $x$ and every $g\in\mathcal G$,
\begin{equation}\label{eq:variance_rounded_concentration}
\left|\sum_{x'}\bigl(\widehat P(x'\mid x)-P(x'\mid x)\bigr)g(x')\right|\leq\sqrt{\frac{2\ell_{n,\delta}}{n-1}
\operatorname{Var}_{X'\sim\widehat P(\cdot\mid x)}\bigl(g(X')\bigr)}
+\frac{7\ell_{n,\delta}}{3(n-1)}.
\end{equation}

For any probability measure $Q$ and square-integrable functions $f$ and $g$,
$\sqrt{\operatorname{Var}_Q(f)}=\inf_{a\in\mathbb R}\|f-a\|_{L^2(Q)}$. The triangle inequality, followed by the infimum over $a$ in both directions, therefore gives
\[
\left|\sqrt{\operatorname{Var}_Q(f)}-\sqrt{\operatorname{Var}_Q(g)}\right|
\leq\|f-g\|_{L^2(Q)}.
\]
Since $|F_{x'}(s)-g_s(x')|\leq1/n$, it follows that
\[
\sqrt{\operatorname{Var}_{X'\sim\widehat P(\cdot\mid x)}\bigl(g_s(X')\bigr)}
\leq\sqrt{\operatorname{Var}_{X'\sim\widehat P(\cdot\mid x)}\bigl(F_{X'}(s)\bigr)}+\frac1n.
\]
The same approximation also gives
\begin{align*}
&\left|\sum_{x'}\bigl(\widehat P(x'\mid x)-P(x'\mid x)\bigr)
\bigl(F_{x'}(s)-g_s(x')\bigr)\right|\\
&\qquad\leq\sum_{x'}\bigl(\widehat P(x'\mid x)+P(x'\mid x)\bigr)
|F_{x'}(s)-g_s(x')|\leq\frac2n.
\end{align*}
Combining these two estimates with \eqref{eq:variance_rounded_concentration} and $n-1\geq n/2$, we obtain, simultaneously for all $x$ and $s$,
\begin{align*}
&\left|\sum_{x'}\bigl(\widehat P(x'\mid x)-P(x'\mid x)\bigr)F_{x'}(s)\right|\\
&\quad\leq
2\sqrt{\frac{\ell_{n,\delta}}n}
\left[\sqrt{\operatorname{Var}_{X'\sim\widehat P(\cdot\mid x)}\bigl(F_{X'}(s)\bigr)}+\frac1n\right]
+\frac{14\ell_{n,\delta}}{3n}+\frac2n\\
&\quad\leq
2\sqrt{\frac{\ell_{n,\delta}}n}
\sqrt{\operatorname{Var}_{X'\sim\widehat P(\cdot\mid x)}\bigl(F_{X'}(s)\bigr)}
+10\frac{\ell_{n,\delta}}n.
\end{align*}
For the last inequality, $\ell_{n,\delta}\geq1$ and $n\geq2$ imply
$\sqrt{\ell_{n,\delta}/n}\leq\ell_{n,\delta}$, so the three remainder terms are bounded by
$(2+14/3+2)\ell_{n,\delta}/n<10\ell_{n,\delta}/n$.
For $\theta\in I_x$, set $s=\psi_x^{-1}(\theta)$. By the CDF update formula \eqref{eq:variance_cdf_operator} and the definition of $v$,
\begin{align*}
\xi_x(\theta)
&=(\widehat{\mathcal B}F)_x(\theta)-(\mathcal BF)_x(\theta)
=\sum_{x'}\bigl(\widehat P(x'\mid x)-P(x'\mid x)\bigr)F_{x'}(s),\\
v_x(\theta)
&=\operatorname{Var}_{X'\sim\widehat P(\cdot\mid x)}\bigl(F_{X'}(s)\bigr).
\end{align*}
Substitution gives \eqref{eq:variance_uniform_concentration} on $I_x$, including its endpoints. Below $I_x$ both CDF updates equal $0$, and above $I_x$ both equal $1$, so $\xi_x(\theta)=0$ outside $I_x$. Since $v_x(\theta)=0$ there by definition, \eqref{eq:variance_uniform_concentration} holds for every $\theta\in[0,\pi]$.

\paragraph{Step 4: accumulated empirical conditional variance.}
Work on $\mathcal E$. All subsequent inequalities hold deterministically for the realized kernel $\widehat P$. Define
\[
\Sigma_x(\theta):=F_x(\theta)(1-F_x(\theta)),
\qquad 0\leq\Sigma\leq\tfrac14\mathbf 1.
\]
For $\theta\in I_x$, let $s=\psi_x^{-1}(\theta)$. Expanding the variance in \eqref{eq:variance_empirical_variance} gives
\begin{align*}
(K\Sigma)_x(\theta)+v_x(\theta)
&=\sum_{x'}\widehat P(x'\mid x)
\bigl(F_{x'}(s)-F_{x'}(s)^2\bigr)\\
&\quad+\sum_{x'}\widehat P(x'\mid x)F_{x'}(s)^2
-\left(\sum_{x'}\widehat P(x'\mid x)F_{x'}(s)\right)^2\\
&=\sum_{x'}\widehat P(x'\mid x)F_{x'}(s)
-\left(\sum_{x'}\widehat P(x'\mid x)F_{x'}(s)\right)^2\\
&=(\widehat{\mathcal B}F)_x(\theta)
\bigl(1-(\widehat{\mathcal B}F)_x(\theta)\bigr).
\end{align*}
Outside $I_x$, $K\Sigma$ and $v$ vanish, and both $\mathcal B F=F$ and $\widehat{\mathcal B}F$ take the same value $0$ or $1$. Thus the identity holds there as well. Since $\widehat{\mathcal B}F=F+\xi$, we obtain the exact pointwise identity
\begin{equation}\label{eq:variance_identity}
v=\Sigma-K\Sigma+(1-2F)\xi-\xi^2.
\end{equation}

For every integer $J\geq1$, let
\[
U_J:=\sum_{k=0}^{J-1}K^k|\xi|.
\]
Applying $K^k$ to \eqref{eq:variance_identity} and summing yields
\begin{align}
\sum_{k=0}^{J-1}K^kv
&=\Sigma-K^J\Sigma
+\sum_{k=0}^{J-1}K^k\bigl((1-2F)\xi-\xi^2\bigr)\notag\\
&\leq\tfrac14\mathbf 1+U_J.
\label{eq:variance_telescope}
\end{align}
Here positivity of $K$ gives $K^J\Sigma\geq0$, and we used $|1-2F|\leq1$ and $-\xi^2\leq0$.
Likewise, \eqref{eq:variance_uniform_concentration}, positivity, and $K^k\mathbf 1\leq\mathbf 1$ imply
\begin{equation}\label{eq:variance_U_initial}
U_J
\leq
2\sqrt{\frac{\ell_{n,\delta}}n}
\sum_{k=0}^{J-1}K^k\sqrt v
+10\frac{J\ell_{n,\delta}}n\mathbf 1.
\end{equation}
Pointwise Cauchy--Schwarz, \eqref{eq:variance_submarkov_jensen}, and \eqref{eq:variance_telescope} give
\begin{align*}
\left(\sum_{k=0}^{J-1}K^k\sqrt v\right)^2
&\leq J\sum_{k=0}^{J-1}(K^k\sqrt v)^2\\
&\leq J\sum_{k=0}^{J-1}K^kv
\leq J\left(\tfrac14\mathbf 1+U_J\right).
\end{align*}
Substituting into \eqref{eq:variance_U_initial}, and using
$\sqrt{\tfrac14\mathbf 1+U_J}\leq\tfrac12\mathbf 1+\sqrt{U_J}$ pointwise, gives
\begin{align*}
U_J
&\leq2\sqrt{\frac{J\ell_{n,\delta}}n}
\sqrt{\tfrac14\mathbf 1+U_J}
+10\frac{J\ell_{n,\delta}}n\mathbf 1\\
&\leq\left(\sqrt{\frac{J\ell_{n,\delta}}n}
+10\frac{J\ell_{n,\delta}}n\right)\mathbf 1
+2\sqrt{\frac{J\ell_{n,\delta}}n}\sqrt{U_J}\\
&\leq\tfrac12U_J+
\left(\sqrt{\frac{J\ell_{n,\delta}}n}
+12\frac{J\ell_{n,\delta}}n\right)\mathbf 1.
\end{align*}
The last step uses $2\sqrt{ab}\leq a/2+2b$ for $a,b\geq0$, with $a=U_J$ pointwise and $b=J\ell_{n,\delta}/n$. Rearranging yields
\begin{equation}\label{eq:variance_U_final}
U_J\leq
\left(2\sqrt{\frac{J\ell_{n,\delta}}n}
+24\frac{J\ell_{n,\delta}}n\right)\mathbf 1.
\end{equation}

\paragraph{Step 5: conclusion and calibration.}
By Step 2 and the definition of $\xi$,
\[
\widehat F^{(\ell+1)}-F=K\bigl(\widehat F^{(\ell)}-F\bigr)+\xi.
\]
Unrolling this recursion for $L$ steps gives
\[
\widehat F^{(L)}-F=K^L\bigl(\widehat F^{(0)}-F\bigr)
+\sum_{k=0}^{L-1}K^k\xi.
\]
Both $\widehat F^{(0)}$ and $F$ are distribution functions, so
$|\widehat F^{(0)}-F|\leq\mathbf 1$ and $\|\widehat F^{(0)}-F\|_{\infty,2}\leq\sqrt\pi$.
By \eqref{eq:variance_K_contraction},
$\|K^L(\widehat F^{(0)}-F)\|_{\infty,2}\leq\sqrt\pi\,\gamma^{L/4}$.
Positivity gives
$|\sum_{k=0}^{L-1}K^k\xi|\leq U_L$, so \eqref{eq:variance_U_final} implies
\begin{equation}\label{eq:variance_cdf_bound}
d_\theta(\widehat\eta^{(L)},\eta^\pi)
=\|\widehat F^{(L)}-F\|_{\infty,2}
\leq\sqrt\pi\left[
\gamma^{L/4}
+2\sqrt{\frac{L\ell_{n,\delta}}n}
+24\frac{L\ell_{n,\delta}}n\right].
\end{equation}
Since $\widehat c_j^{(L)}(x)=\int T_j\,d\widehat\eta^{(L)}(x)$ by Step 1 and $c_j^\pi(x)=\int T_j\,d\eta^\pi(x)$ by definition, \eqref{eq:finite-cheb-dtheta-app} turns \eqref{eq:variance_cdf_bound} into \eqref{eq:variance_moment_bound} for every $m \in \mathbb N$ simultaneously. This proves the first claim of Theorem \ref{thm:variance_chebyshev}. Every step after construction of $\mathcal E$ is deterministic, and $\mathcal E$ is independent of $L$, so this assertion is also simultaneous over all $L\geq1$.

For the calibration, fix $0<\Gamma\leq1$ and let $L_\Gamma$ be given by \eqref{eq:variance_calibration}. To cover every $L\geq L_\Gamma$ at the stated sample size, unroll only the last $L_\Gamma$ updates:
\[
\widehat F^{(L)}-F
=K^{L_\Gamma}\bigl(\widehat F^{(L-L_\Gamma)}-F\bigr)
+\sum_{k=0}^{L_\Gamma-1}K^k\xi.
\]
By Step 1, $\widehat F^{(L-L_\Gamma)}$ is a genuine distribution function, so
$\|\widehat F^{(L-L_\Gamma)}-F\|_{\infty,2}\leq\sqrt\pi$ for every realization of the batch. Applying \eqref{eq:variance_K_contraction} and \eqref{eq:variance_U_final} again therefore gives
\begin{equation}\label{eq:variance_last_updates}
\left[\sum_{j=1}^m
\frac{(\widehat c_j^{(L)}(x)-c_j^\pi(x))^2}{j^2}\right]^{1/2}
\leq\frac{\pi}{\sqrt2}\left[
\gamma^{L_\Gamma/4}
+2\sqrt{\frac{L_\Gamma\ell_{n,\delta}}n}
+24\frac{L_\Gamma\ell_{n,\delta}}n\right],
\qquad L\geq L_\Gamma.
\end{equation}
The definition of $L_\Gamma$ gives
\[
\frac{\pi}{\sqrt2}\gamma^{L_\Gamma/4}\leq\frac\Gamma2.
\]
The sample requirement gives $L_\Gamma\ell_{n,\delta}/n\leq\Gamma^2/(128\pi^2)$, whence
\begin{align*}
\frac{\pi}{\sqrt2}\,2\sqrt{\frac{L_\Gamma\ell_{n,\delta}}n}
&\leq\frac\Gamma8,\\
\frac{\pi}{\sqrt2}\,24\frac{L_\Gamma\ell_{n,\delta}}n
&\leq\frac{3\Gamma^2}{16\sqrt2\,\pi}\leq\frac\Gamma8.
\end{align*}
The last inequality uses $\Gamma\leq1$ and $3\leq2\sqrt2\,\pi$.
The right-hand side of \eqref{eq:variance_last_updates} is thus at most $3\Gamma/4\leq\Gamma$, uniformly over $x$, $m \in \mathbb N$, and $L\geq L_\Gamma$. This completes the proof of Theorem \ref{thm:variance_chebyshev}.

\begin{proof}[Proof of Corollary 1]
Let
\[
\widehat\eta_m(x):=\bigl(z\mapsto2(1-\gamma)z-1\bigr)_\#\widehat\nu_m(x),
\]
a probability measure on $[-1,1]$ whose Chebyshev moments are $\widehat c_{1:m}^{(L)}(x)$. Such a measure exists, since $\widehat\eta^{(L)}(x)$ itself is one by Step 1.
Put $\Gamma:=(1-\gamma)\varepsilon\in(0,1]$. By the calibrated part of Theorem~\ref{thm:variance_chebyshev}, the sample requirement \eqref{eq:variance_cor_samples} and $L\geq L_\Gamma$ ensure, on the event $\mathcal E$, that
\[
\sum_{j=1}^m
\frac{(\widehat c_j^{(L)}(x)-c_j^\pi(x))^2}{j^2}\leq\Gamma^2
\qquad\text{for every }x\in\mathcal X.
\]
This is exactly the hypothesis in \eqref{eq:musco-cheb-main} for the pair
$(\eta^\pi(x),\widehat\eta_m(x))$, and therefore
\[
\max_{x\in\mathcal X}W_1(\widehat\eta_m(x),\eta^\pi(x))
\leq\frac{36}{m}+\Gamma\leq2\Gamma.
\]
Since $Z^\pi=(Y^\pi+1)/(2(1-\gamma))$ and $W_1$ scales linearly under affine maps,
\[
\max_{x\in\mathcal X}W_1(\widehat\nu_m(x),\nu^\pi(x))
=\frac{\max_{x\in\mathcal X}W_1(\widehat\eta_m(x),\eta^\pi(x))}{2(1-\gamma)}
\leq\frac{\Gamma}{1-\gamma}=\varepsilon.
\]

We now give an explicit sufficient sample count and verify its order, since $\ell_{n,\delta}$ itself depends on $n$. Define
\begin{equation}\label{eq:variance_explicit_samples}
a_\Gamma:=128\pi^2\frac{L_\Gamma}{\Gamma^2},
\qquad
n_0:=\left\lceil 2a_\Gamma\log
\frac{8a_\Gamma|\mathcal X|(|\mathcal X|+1)}{\delta}\right\rceil.
\end{equation}
Every integer $n\geq n_0$ satisfies \eqref{eq:variance_cor_samples}. Indeed, for $n\geq1$,
\[
\ell_{n,\delta}
=\log\frac{4|\mathcal X|(n|\mathcal X|+1)}{\delta}
\leq\log\frac{4|\mathcal X|(|\mathcal X|+1)n}{\delta}.
\]
The function
\[
t\longmapsto t-a_\Gamma\log
\frac{4|\mathcal X|(|\mathcal X|+1)t}{\delta}
\]
has derivative $1-a_\Gamma/t\geq0$ for $t\geq a_\Gamma$. At
\[
t=2a_\Gamma\log\frac{8a_\Gamma|\mathcal X|(|\mathcal X|+1)}{\delta},
\]
which exceeds $a_\Gamma$ since $a_\Gamma\geq128\pi^2$, $|\mathcal X|\geq1$, and $\delta<1$, we have
\begin{align*}
a_\Gamma\log\frac{4|\mathcal X|(|\mathcal X|+1)t}{\delta}
&=a_\Gamma\log\frac{8a_\Gamma|\mathcal X|(|\mathcal X|+1)}{\delta}
+a_\Gamma\log\log\frac{8a_\Gamma|\mathcal X|(|\mathcal X|+1)}{\delta}\\
&\leq2a_\Gamma\log\frac{8a_\Gamma|\mathcal X|(|\mathcal X|+1)}{\delta}=t.
\end{align*}
Here we used $\log\log y\leq\log y$ for $y>1$, which follows from $\log u\leq u$ for $u>0$ applied to $u=\log y$. Thus rounding this value of $t$ up to $n_0$ and then increasing $n$ preserve
\[
n\geq a_\Gamma\log\frac{4|\mathcal X|(|\mathcal X|+1)n}{\delta}
\geq a_\Gamma\ell_{n,\delta}.
\]
In particular $n_0\geq2$, so the condition $n\geq2$ is also satisfied.

Finally, $\log(1/\gamma)\geq1-\gamma$ gives
\[
L_\Gamma
\leq1+\frac{4\log(\sqrt2\,\pi/\Gamma)}{1-\gamma}
=O\!\left(\frac{\log(e/\Gamma)}{1-\gamma}\right).
\]
It follows from \eqref{eq:variance_explicit_samples} that
\[
n_0=\widetilde O\!\left(\frac{1}{(1-\gamma)\Gamma^2}\right)
=\widetilde O\!\left(\frac{1}{(1-\gamma)^3\varepsilon^2}\right).
\]
The suppressed logarithmic factors depend only on $|\mathcal X|$, $1/\delta$, $(1-\gamma)^{-1}$, and $1/\Gamma$. There are $n|\mathcal X|$ sampled transitions, because the same batch is reused at every iteration. Each iteration of \eqref{eq:empirical-moment-iteration} costs $O(m\min\{n,|\mathcal X|\}+m^2)$ operations per state, since each row of $\widehat P$ has at most $\min\{n,|\mathcal X|\}$ non-zero entries.
\end{proof}

\section{Experimental details}
\label{app:dmc-details}

This appendix provides the full numerical results and experimental
configuration for the DeepMind Control experiments of
Section~\ref{sec:dmc-control}. 
\paragraph{Number of moments.} We first study how the number of moments $m$ affects MaxEnt-DQN. We train it with $m\in\{2,3,4,5,8,12,20\}$ on the six DMC tasks with a budget of $3$M environment frames, keeping every other setting as in Section\ref{sec:dmc-control}, and re-evaluate the final checkpoint of each run on $100$ fresh episodes (Table~\ref{tab:dmc-m-ablation}). Two moments are not enough: the maximum-entropy density is then a truncated Gaussian, and the agent fails on cartpole-swingup\_sparse and reacher-hard. From $m=3$ to $m=12$ the mean return over tasks varies by less than $30$, and no single value is best on every task. At $m=20$ performance starts to degrade, mostly through one unstable seed on cartpole-swingup\_sparse. 
We choose then $m=4$ as the candidate to compare MaxEnt-DQN with the other distributional methods. 

\begin{table}[h!]
\centering
\footnotesize
\setlength{\tabcolsep}{3pt}
\begin{tabular}{l r@{\,$\pm$\,}l r@{\,$\pm$\,}l r@{\,$\pm$\,}l r@{\,$\pm$\,}l r@{\,$\pm$\,}l r@{\,$\pm$\,}l r@{\,$\pm$\,}l}
\toprule
Task & \multicolumn{2}{c}{$m=2$} & \multicolumn{2}{c}{$m=3$} & \multicolumn{2}{c}{$m=4$} & \multicolumn{2}{c}{$m=5$} & \multicolumn{2}{c}{$m=8$} & \multicolumn{2}{c}{$m=12$} & \multicolumn{2}{c}{$m=20$} \\
\midrule
cartpole-swingup\_sparse & 476 & 435 & 796 & 79 & 778 & 54 & 798 & 8 & \textbf{825} & \textbf{19} & 801 & 22 & 665 & 268 \\
reacher-easy & 959 & 8 & 953 & 19 & \textbf{965} & \textbf{20} & 964 & 11 & 958 & 23 & 954 & 15 & 942 & 19 \\
reacher-hard & 465 & 415 & 940 & 15 & \textbf{949} & \textbf{14} & 943 & 9 & 906 & 32 & 897 & 25 & 912 & 18 \\
finger-turn\_easy & 868 & 23 & 878 & 18 & \textbf{891} & \textbf{30} & 884 & 14 & 811 & 23 & 808 & 33 & 843 & 41 \\
finger-turn\_hard & 814 & 70 & \textbf{833} & \textbf{21} & 825 & 36 & 806 & 42 & 760 & 31 & 752 & 33 & 759 & 25 \\
finger-spin & 744 & 109 & 764 & 45 & 848 & 43 & 802 & 31 & 877 & 53 & \textbf{887} & \textbf{25} & 852 & 55 \\
\midrule
Mean over tasks & \multicolumn{1}{r@{}}{721} & & \multicolumn{1}{r@{}}{861} & & \multicolumn{1}{r@{}}{\textbf{876}} & & \multicolumn{1}{r@{}}{866} & & \multicolumn{1}{r@{}}{856} & & \multicolumn{1}{r@{}}{850} & & \multicolumn{1}{r@{}}{829} \\
\bottomrule
\end{tabular}
\caption{Ablation on the number of moments $m$ of MaxEnt-DQN. Final checkpoints, after $3$M environment frames, re-evaluated on $100$ fresh episodes (seeds $50000$--$50099$). Each entry is the mean $\pm$ standard deviation over $5$ training seeds of the per-seed mean return; bold marks the highest mean per task. }
\label{tab:dmc-m-ablation}
\end{table}

Figure~\ref{fig:dmc-control} reports the
learning curves obtained from periodic evaluations during training; the
tables below complement these curves with independent evaluations of the
trained policies.

Table~\ref{tab:dmc-reeval-best} reports the performance of the best
checkpoint from each training run, where the checkpoint is selected using
the periodic in-training evaluations. Each selected checkpoint is then
re-evaluated on $100$ fresh episodes, disjoint from those used for
checkpoint selection. The reported values are the mean and standard
deviation across the $10$ training seeds. Table~\ref{tab:dmc-reeval-final}
uses the same evaluation protocol for the final checkpoint of each run,
providing a measure of end-of-training performance that does not depend on
checkpoint selection.
\begin{table}[h!]
\centering
\small
\begin{tabular}{l r@{\,$\pm$\,}l r@{\,$\pm$\,}l r@{\,$\pm$\,}l r@{\,$\pm$\,}l r@{\,$\pm$\,}l}
\toprule
Task & \multicolumn{2}{c}{DQN} & \multicolumn{2}{c}{C51} & \multicolumn{2}{c}{QR-DQN} & \multicolumn{2}{c}{MMDQN} & \multicolumn{2}{c}{MaxEnt-DQN} \\
\midrule
reacher-easy & 934 & 22 & 951 & 21 & \textbf{960} & \textbf{15} & 941 & 25 & \textbf{960} & \textbf{14} \\
cartpole-swingup\_sparse & 776 & 36 & 811 & 16 & 788 & 29 & 700 & 237 & \textbf{818} & \textbf{17} \\
finger-turn\_easy & 244 & 29 & 829 & 53 & \textbf{899} & \textbf{32} & 521 & 71 & 857 & 48 \\
finger-turn\_hard & 147 & 30 & 839 & 43 & 846 & 62 & 410 & 95 & \textbf{849} & \textbf{36} \\
finger-spin & 879 & 21 & \textbf{914} & \textbf{32} & 844 & 40 & 815 & 32 & 796 & 73 \\
reacher-hard & 932 & 28 & 942 & 17 & \textbf{955} & \textbf{15} & 952 & 11 & 935 & 24 \\
\midrule
Mean over tasks & \multicolumn{1}{r@{}}{652} &  & \multicolumn{1}{r@{}}{881} &  & \multicolumn{1}{r@{}}{\textbf{882}} &  & \multicolumn{1}{r@{}}{723} &  & \multicolumn{1}{r@{}}{869} & \\
\bottomrule
\end{tabular}
\caption{Best checkpoints re-evaluated on $100$ fresh episodes (seeds $50000$--$50099$), disjoint from the in-training evaluations used to select them ($20$ episodes every $25\,000$ decisions). Each entry is the mean $\pm$ standard deviation over $10$ training seeds of the per-seed mean return; bold marks the highest mean per task. All tasks are trained for $3$M environment frames. C51, QR-DQN and MMDQN use $51$ atoms, quantiles and particles, respectively; MMDQN uses the kernel bandwidths of the original paper applied to returns divided by $20$ (bandwidths $h\to 400h$), and MaxEnt-DQN uses $m=4$ moments.}
\label{tab:dmc-reeval-best}
\end{table}

\begin{table}[h!]
\centering
\small
\begin{tabular}{l r@{\,$\pm$\,}l r@{\,$\pm$\,}l r@{\,$\pm$\,}l r@{\,$\pm$\,}l r@{\,$\pm$\,}l}
\toprule
Task & \multicolumn{2}{c}{DQN} & \multicolumn{2}{c}{C51} & \multicolumn{2}{c}{QR-DQN} & \multicolumn{2}{c}{MMDQN} & \multicolumn{2}{c}{MaxEnt-DQN} \\
\midrule
reacher-easy & 910 & 53 & 956 & 18 & 925 & 62 & 885 & 61 & \textbf{966} & \textbf{14} \\
cartpole-swingup\_sparse & 670 & 247 & 691 & 170 & \textbf{735} & \textbf{135} & 544 & 370 & 712 & 241 \\
finger-turn\_easy & 224 & 34 & 854 & 28 & \textbf{902} & \textbf{44} & 545 & 67 & 888 & 24 \\
finger-turn\_hard & 132 & 35 & 823 & 36 & \textbf{864} & \textbf{65} & 437 & 71 & 840 & 39 \\
finger-spin & 863 & 32 & \textbf{914} & \textbf{34} & 842 & 37 & 804 & 36 & 801 & 77 \\
reacher-hard & 704 & 374 & 928 & 26 & 852 & 296 & 827 & 289 & \textbf{931} & \textbf{49} \\
\midrule
Mean over tasks & \multicolumn{1}{r@{}}{584} &  & \multicolumn{1}{r@{}}{\textbf{861}} &  & \multicolumn{1}{r@{}}{853} &  & \multicolumn{1}{r@{}}{674} &  & \multicolumn{1}{r@{}}{856} & \\
\bottomrule
\end{tabular}
\caption{Final checkpoints (the network at the end of training), re-evaluated as in Table~\ref{tab:dmc-reeval-best}: mean $\pm$ standard deviation over $10$ seeds of the mean return over $100$ fresh episodes (seeds $50000$--$50099$); bold marks the highest mean per task.}
\label{tab:dmc-reeval-final}
\end{table}

\begin{table}[h!]
\centering
\small
\renewcommand{\arraystretch}{1.08}
\setlength{\tabcolsep}{5pt}
\begin{tabularx}{\linewidth}{@{}
  >{\raggedright\arraybackslash}p{0.43\linewidth}
  >{\raggedright\arraybackslash}X@{}}
\toprule
\textbf{Hyperparameter} & \textbf{Value} \\
\midrule

\multicolumn{2}{@{}l}{\textit{Optimization}}\\[-2pt]
Network & MLP, $2\times256$, ReLU \\
Optimizer & Adam, lr $3\times10^{-4}$,
$\epsilon_{\mathrm{Adam}}=1.5\times10^{-4}$ \\
Batch size & $64$ \\
Gradient clipping & $10$ \\
Gradient steps / decision & $1$ \\
\addlinespace[2pt]

\multicolumn{2}{@{}l}{\textit{Bellman update}}\\[-2pt]
Discount $\gamma$ & $0.99$ \\
$n$-step return & $3$ \\
Target update & Polyak, $\tau=0.005$ \\
Bootstrap & Double DQN \\
\addlinespace[2pt]

\multicolumn{2}{@{}l}{\textit{Data collection}}\\[-2pt]
Replay capacity & $5\times10^5$ \\
Parallel environments & $32$ \\
Learning starts & $10\,000$ decisions \\
Exploration & $\epsilon:1\rightarrow0.01$ over first $10\%$ \\
Action repeat & $2$ \\
Action bins & $11$ per dimension \\
\bottomrule
\end{tabularx}
\caption{Shared hyperparameters for all DeepMind Control agents.}
\label{tab:dmc-shared-hparams}
\end{table}

\begin{table}[h!]
\centering
\small
\renewcommand{\arraystretch}{1.08}
\setlength{\tabcolsep}{5pt}
\begin{tabularx}{\linewidth}{@{}
  >{\raggedright\arraybackslash}p{0.43\linewidth}
  >{\raggedright\arraybackslash}X@{}}
\toprule
\textbf{Hyperparameter} & \textbf{Value} \\
\midrule

\multicolumn{2}{@{}l}{
  \textit{MaxEnt-DQN} 
}\\[-2pt]
Number of moments $m$ & $4$ \\
Head output (per action)
  & Natural parameters $\lambda\in\mathbb{R}^{m}$ \\
Basis & Chebyshev $T_1,\dots,T_m$ on $[-1,1]$ \\
Quadrature rule & Gauss--Legendre, $501$ nodes \\
Moment weights $w_k$ & $1/k^2$ \\
Return support $[v_{\min},v_{\max}]$ & $[0,200]$ \\
\addlinespace[2pt]

\multicolumn{2}{@{}l}{\textit{C51}}\\[-2pt]
Number of atoms $N$ & $51$ \\
Return support $[v_{\min},v_{\max}]$ & $[0,200]$ \\
Loss & Cross-entropy to projected target \\
\addlinespace[2pt]

\multicolumn{2}{@{}l}{\textit{QR-DQN}}\\[-2pt]
Number of quantiles $N$ & $51$ \\
Quantile levels $\tau_i$ & $(2i-1)/(2N)$ \\
Huber threshold $\kappa$ & $1$ \\
\addlinespace[2pt]

\multicolumn{2}{@{}l}{\textit{MMDQN}}\\[-2pt]
Number of particles $N$ & $51$ \\
Kernel & $\sum_h \exp\!\bigl(-(x-y)^2/h\bigr)$ \\
Bandwidths $h$ & $\{400,800,\dots,4000\}$ \\
\bottomrule
\end{tabularx}
\caption{Method-specific hyperparameters.}
\label{tab:hp-method-specific}
\end{table}
The two evaluations give a consistent picture. MaxEnt-DQN remains close
to C51 and QR-DQN both at the best selected checkpoint and at the end of
training, despite representing each return distribution with only $4$
moments rather than $51$ atoms or quantiles. The final-checkpoint results
also show that its performance is not driven only by transient peaks in
the training curves. MMDQN, which uses $51$ particles and matches moments
implicitly through the MMD loss, performs substantially worse on these
tasks. Tables~\ref{tab:dmc-shared-hparams} and \ref{tab:hp-method-specific} give the complete experimental configuration. The MMD kernel follows \citet{nguyen2021distributional}.

\subsection{Computational cost}
\label{app:compute}

Table~\ref{tab:compute} reports the time and peak GPU memory of one training update. On the tasks of Section~\ref{sec:dmc-control} ($d\le2$), all agents take between
$1.1$ and $2.6$\,ms per update, and at $|\mathcal A|=121$ MaxEnt-DQN has $8.5$ times fewer
parameters than C51, QR-DQN and MMDQN. For larger action sets, MaxEnt-DQN is about as fast as
C51, QR-DQN and MMDQN, uses $5$ to $11$ times less memory and still fits on the GPU when they
do not.

\begin{table}[h!]
\centering
\small
\begin{tabular}{@{}rrrrrrr@{}}
\toprule
$d$ & $|\mathcal A|$ & DQN & C51 & QR-DQN & MMDQN & MaxEnt-DQN \\
\midrule
\multicolumn{7}{@{}l}{\textit{Time per update (ms)}} \\
1 & 11 & 1.18 & 1.54 & 1.46 & 2.62 & 1.88 \\
2 & 121 & 1.15 & 1.48 & 1.46 & 2.59 & 1.83 \\
4 & 14\,641 & 1.20 & 24.9 & 24.2 & 24.6 & 25.4 \\
5 & 161\,051 & 5.33 & 270 & 262 & 263 & 282 \\
6 & 1\,771\,561 & 56.8 & OOM & OOM & OOM & 3\,101 \\
\addlinespace
\multicolumn{7}{@{}l}{\textit{Peak GPU memory (MiB)}} \\
1 & 11 & 18 & 21 & 25 & 38 & 21 \\
2 & 121 & 18 & 51 & 53 & 65 & 50 \\
4 & 14\,641 & 93 & 3\,917 & 3\,869 & 3\,869 & 824 \\
5 & 161\,051 & 851 & 42\,344 & 42\,331 & 42\,331 & 3\,841 \\
6 & 1\,771\,561 & 9\,134 & OOM & OOM & OOM & 36\,989 \\
\bottomrule
\end{tabular}
\caption{Cost of one training update against the action dimension $d$ ($|\mathcal A|=11^d$ actions; $d=1$: cartpole, pendulum, acrobot; $d=2$: ball\_in\_cup, finger, point\_mass, reacher; $d=4$: hopper; $d=5$: fish, manipulator, swimmer6; $d=6$: cheetah, walker). Minibatch of $64$, MLP $2\times256$, Adam and Polyak target update, in standard (uncompiled) PyTorch as in our training code, on an otherwise idle NVIDIA L40S; median of $5$ timings. Peak memory covers the networks, the optimizer state and the temporary arrays of the update, not the replay buffer, which is the same for all agents. C51, QR-DQN and MMDQN use $51$ atoms, quantiles and particles, and MaxEnt-DQN $m=4$ moments. For $d\ge4$, the greedy action of C51 and MaxEnt-DQN is computed over chunks of $2{,}048$ actions, which gives the same result with less memory. OOM: out of memory on the $46$\,GB GPU.}
\label{tab:compute}
\end{table}
\FloatBarrier
\subsection{The need for the \texorpdfstring{$\lambda$}{lambda}-parameterization}
\label{app:lambda-param}

The network of MaxEnt-DQN outputs natural parameters $\lambda_\theta(x,a)$ and
the moments it fits are those of the density $p_{\lambda_\theta(x,a)}$. The direct alternative
discussed in Remark~\ref{rem:lambda-param} is to let the network output the moment vector itself and to train it
with the same loss. We call this rule \emph{Moment-DRL} (Algorithm~\ref{alg:moment_drl}) and
its deep instantiation \emph{Moment-DQN}. Its network outputs
$M_\theta(x,a)=\bigl(M_{\theta,1}(x,a),\ldots,M_{\theta,m}(x,a)\bigr)\in\mathbb R^m$, read as the
first $m$ power moments of the normalized return, with the convention $M_{\theta,0}\equiv1$.
Compared with Algorithm~\ref{alg:maxent_drl}, the network output $M_\theta$ replaces the
moments $\mu(\lambda_\theta)$ of the MaxEnt density, no quadrature grid is needed, and the loss
has an optional penalty $\mathcal P$, defined below, with weight $\beta\ge0$.

\begin{algorithm}[h!]
\caption{Moment-DRL}
\label{alg:moment_drl}
\begin{algorithmic}
\Require $m$, support $[v_{\min},v_{\max}]$, penalty weight $\beta\ge0$
\Statex \textbf{input} $x,a,r,x',\gamma$
\State $a^\star\gets\argmax_{a'}M_{\bar\theta,1}(x',a')$
\State $\bar v\gets(v_{\max}+v_{\min})/2$, $D\gets(v_{\max}-v_{\min})/2$
\State $\widetilde r\gets\bigl(r-(1-\gamma)\bar v\bigr)/D$
\State $\widehat\mu_k\gets
\sum_{j=0}^{k}\binom{k}{j}\widetilde r^{\,k-j}\gamma^j
M_{\bar\theta,j}(x',a^\star)$, \quad $k=0,\ldots,m$
\State $\widehat c\gets\operatorname{cheb}(\widehat\mu)$,
\quad $c\gets\operatorname{cheb}\bigl(1,M_\theta(x,a)\bigr)$
\Statex \textbf{output}
$\mathcal L_{\mathrm{M}}
=\sum_{k=1}^{m}\frac1{k^2}\left(\widehat c_k-c_k\right)^2
+\beta\,\mathcal P\bigl(M_\theta(x,a)\bigr)$
\end{algorithmic}
\end{algorithm}

\paragraph{Feasibility penalty.}
Nothing constrains $M_\theta(x,a)$ to be the moment vector of a distribution. With
$\mu_0=1$ and $m=2k$, a vector $\mu=(\mu_1,\ldots,\mu_m)$ is the moment vector of a
probability measure on $[-1,1]$ if and only if \citep{schmudgen2017moment}
\begin{equation}
\label{eq:hausdorff}
H(\mu):=\bigl(\mu_{i+j}\bigr)_{i,j=0}^{k}\succeq0
\qquad\text{and}\qquad
L(\mu):=\bigl(\mu_{i+j}-\mu_{i+j+2}\bigr)_{i,j=0}^{k-1}\succeq0 ,
\end{equation}
and for odd $m=2k+1$ the two matrices are
$\bigl(\mu_{i+j}\pm\mu_{i+j+1}\bigr)_{i,j=0}^{k}$.  The penalty sums the
negative parts of the eigenvalues $e_i(A)$ of these matrices,
\begin{equation}
\label{eq:feas-penalty}
\mathcal P(\mu)=\sum_{A\in\{H(\mu),\,L(\mu)\}}\ \sum_{i}\max\bigl\{0,\,-e_i(A)-\epsilon\bigr\},
\qquad \epsilon=10^{-6}.
\end{equation}
 It vanishes if and only if $\mu$ satisfies \eqref{eq:hausdorff} up
to the tolerance $\epsilon$. For $m\le5$ these matrices are at most $3\times3$, and we compute
their eigenvalues in closed form; for larger $m$, a batched eigensolver is needed
(Appendix~\ref{app:compute}).

\paragraph{Setup.}
 We train Moment-DQN  with $m=4$, without the penalty ($\beta=0$) and with $\beta=0.1$, on the six tasks of Section~\ref{sec:dmc-control} with all other settings unchanged.
We compare it with MaxEnt-DQN ($m=4$) on the same $5$ seeds.

\begin{figure}[h!]
  \centering
  \includegraphics[width=0.92\linewidth]{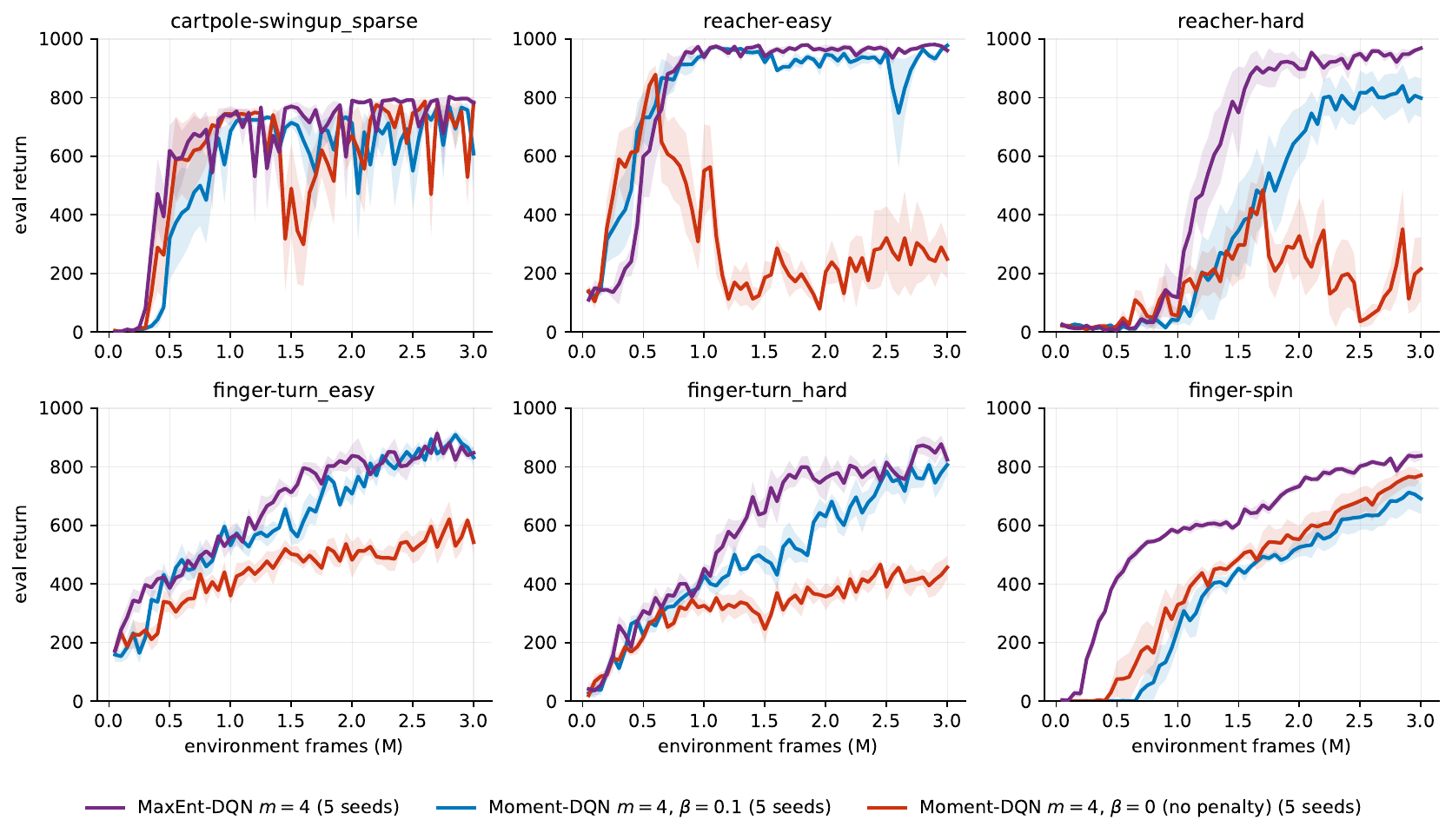}
  \caption{%
Greedy-evaluation return of MaxEnt-DQN and of Moment-DQN without ($\beta=0$) and with
($\beta=0.1$) the feasibility penalty~\eqref{eq:feas-penalty}, all with $m=4$ moments.
Lines show the mean over $5$ seeds and bands $\pm1$ standard error.%
}
  \label{fig:moment-vs-maxent}
\end{figure}

\begin{table}[h!]
\centering
\footnotesize
\setlength{\tabcolsep}{3pt}
\resizebox{\linewidth}{!}{%
\begin{tabular}{l r@{\,$\pm$\,}l r@{\,$\pm$\,}l r@{\,$\pm$\,}l r@{\,$\pm$\,}l r@{\,$\pm$\,}l r@{\,$\pm$\,}l}
\toprule
 & \multicolumn{6}{c}{Best checkpoint} & \multicolumn{6}{c}{Final checkpoint} \\
\cmidrule(lr){2-7}\cmidrule(lr){8-13}
 & \multicolumn{2}{c}{Moment-DQN} & \multicolumn{2}{c}{Moment-DQN} & \multicolumn{2}{c}{MaxEnt-DQN} & \multicolumn{2}{c}{Moment-DQN} & \multicolumn{2}{c}{Moment-DQN} & \multicolumn{2}{c}{MaxEnt-DQN} \\
Task & \multicolumn{2}{c}{$\beta=0$} & \multicolumn{2}{c}{$\beta=0.1$} & \multicolumn{2}{c}{} & \multicolumn{2}{c}{$\beta=0$} & \multicolumn{2}{c}{$\beta=0.1$} & \multicolumn{2}{c}{} \\
\midrule
reacher-easy & 878 & 47 & \textbf{956} & \textbf{17} & 949 & 14 & 198 & 144 & 956 & 12 & \textbf{965} & \textbf{20} \\
cartpole-swingup\_sparse & 800 & 28 & 775 & 24 & \textbf{806} & \textbf{3} & \textbf{781} & \textbf{26} & 595 & 317 & 778 & 54 \\
finger-turn\_easy & 535 & 29 & 866 & 62 & \textbf{881} & \textbf{40} & 505 & 44 & 868 & 60 & \textbf{891} & \textbf{30} \\
finger-turn\_hard & 426 & 40 & 766 & 67 & \textbf{855} & \textbf{37} & 423 & 38 & 798 & 39 & \textbf{825} & \textbf{36} \\
finger-spin & 776 & 54 & 709 & 122 & \textbf{834} & \textbf{42} & 773 & 45 & 698 & 125 & \textbf{848} & \textbf{43} \\
reacher-hard & 661 & 65 & 814 & 193 & \textbf{952} & \textbf{12} & 204 & 239 & 789 & 145 & \textbf{949} & \textbf{14} \\
\midrule
Mean over tasks & \multicolumn{1}{r@{}}{679} &  & \multicolumn{1}{r@{}}{814} &  & \multicolumn{1}{r@{}}{\textbf{880}} &  & \multicolumn{1}{r@{}}{481} &  & \multicolumn{1}{r@{}}{784} &  & \multicolumn{1}{r@{}}{\textbf{876}} & \\
\bottomrule
\end{tabular}
}

\caption{Moment-DQN against MaxEnt-DQN on the six DMC tasks, both with $m=4$ moments, the weighted Chebyshev loss of Algorithm~\ref{alg:maxent_drl} and the training configuration of Section~\ref{sec:dmc-control}. Best and final checkpoints are re-evaluated on $100$ fresh episodes (seeds $50000$--$50099$), as in Tables~\ref{tab:dmc-reeval-best} and~\ref{tab:dmc-reeval-final}. Each entry is the mean $\pm$ standard deviation over $5$ training seeds of the per-seed mean return; bold marks the highest mean per task and checkpoint type. $\beta$ is the weight of the feasibility penalty~\eqref{eq:feas-penalty}.}
\label{tab:moment-vs-maxent}
\end{table}

\paragraph{Results.}
Moment-DQN performs worse than MaxEnt-DQN overall (Figure~\ref{fig:moment-vs-maxent},
Table~\ref{tab:moment-vs-maxent}). Without the penalty, it is unstable and collapses on two
tasks. The penalty improves it substantially but does not close the gap. Moment-DQN is also much
less consistent across seeds than MaxEnt-DQN, with or without the penalty: averaged over tasks,
the standard deviation of its final return across seeds is $89$ without the penalty and $116$
with it, against $33$ for MaxEnt-DQN.
At the states visited by the final policies, $93\%$ of the moment vectors predicted by
Moment-DQN without the penalty and $12.5\%$ with it violate \eqref{eq:hausdorff} (an eigenvalue
of $H$ or $L$ below $-10^{-3}$), so that no distribution matches them, whereas those of
MaxEnt-DQN are valid by construction.

\FloatBarrier
\section{The MaxEnt-DQN Algorithm}
\label{app:maxent_dqn}

This appendix gives the complete MaxEnt-DQN pipeline, of which
Algorithm~\ref{alg:maxent_drl} states only the per-transition loss.

\paragraph{Quantities evaluated on the grid.}
Recall that the return support $[v_{\min},v_{\max}]$ fixes
$\bar v=\frac{v_{\max}+v_{\min}}{2}$, 
$D=\frac{v_{\max}-v_{\min}}{2},
$
and that the network output $\lambda_\theta(x,a)\in\mathbb R^{m}$ specifies the
density $p_{\lambda_\theta(x,a)}$ of the normalized return
$\widetilde Z_\theta(x,a)$ on $[-1,1]$. Denote the Gauss--Legendre grid
$\{(y_g,\omega_g)\}_{g=1}^{N_q}$,  the moment quantities used in the algorithm
are evaluated through the quadrature approximations
\[
\mu_j(\lambda)=\sum_{g=1}^{N_q}p_{\lambda,g}\,y_g^{\,j},
\qquad
c_j(\lambda)=\sum_{g=1}^{N_q}p_{\lambda, g}\,T_j(y_g),
\]
with $\mu_0\equiv1$ and $\mathrm{cheb}(\cdot)$ the fixed linear change of basis
from power to Chebyshev moments. The mean return predicted by the network is
recovered as $Q_\theta(x,a)=\bar v+D\,\mu_1(\lambda_\theta(x,a))$, which is what
the behavior policy and the greedy action are computed from. The complete algorithm is summarized in Algorithm \ref{alg:maxent_dqn_full}.

\begin{algorithm}[h!]
\caption{MaxEnt-DQN}
\label{alg:maxent_dqn_full}
\begin{algorithmic}[1]
\Statex \textbf{Require:} moment budget $m$, Gauss--Legendre grid
  $\{(y_g,\omega_g)\}_{g=1}^{N_q}$, return support
  $[v_{\min},v_{\max}]$, discount factor $\gamma\in[0,1)$,
  learning rate $\alpha$, minibatch size $|\mathcal B|$,
  replay buffer $\mathcal M$, main network $\lambda_\theta$,
  target network $\lambda_{\bar\theta}$,
  target-update interval $C\in\{1,2,\ldots\}$,
  mixing coefficient $\tau\in(0,1]$

\State Initialize $\theta$ and $\bar\theta\gets\theta$; set
  $\bar v\gets(v_{\max}+v_{\min})/2$ and
  $D\gets(v_{\max}-v_{\min})/2$

\For{$t=1,2,\ldots$}
  \State Take action $a_t$ $\varepsilon$-greedy w.r.t.\
    $Q_\theta(x,a)=\bar v+D\,\mu_1(\lambda_\theta(x,a))$,
    receive reward $r_t\sim\rho(\cdot\mid x_t,a_t)$,
    and observe $x_{t+1}\sim p(\cdot\mid x_t,a_t)$

  \State Store $(x_t,a_t,r_t,x_{t+1})$ in the replay buffer
    $\mathcal M$

  \State Draw a random minibatch $\mathcal B$ of transition
    samples $(x,a,r,x')$ from $\mathcal M$

  \For{each $(x,a,r,x')\in\mathcal B$}
    \State Compute a greedy action
    \[
      a^\star\gets
      \operatorname*{arg\,max}_{a'\in\mathcal A}
      \mu_1\bigl(\lambda_{\theta}(x',a')\bigr)
    \]

    \State Normalize the reward
    \[
      \widetilde r\gets
      \bigl(r-(1-\gamma)\bar v\bigr)/D
    \]

    \State Compute the empirical Bellman target moments
      and change basis
    \begin{align*}
      \widehat\mu_k
      &\gets
      \sum_{j=0}^{k}\binom{k}{j}
      \widetilde r^{\,k-j}\gamma^{\,j}
      \mu_j\bigl(\lambda_{\bar\theta}(x',a^\star)\bigr),
      \qquad k=0,\ldots,m,\\
      \widehat c
      &\gets \mathrm{cheb}(\widehat\mu)
    \end{align*}

    \State Evaluate the per-transition loss
    \[
      \mathcal L_{\mathrm{ME}}(\theta;x,a,r,x')
      \gets
      \sum_{k=1}^{m}\frac{1}{k^{2}}
      \Bigl(
        \widehat c_k
        -c_k\bigl(\lambda_\theta(x,a)\bigr)
      \Bigr)^{2}
    \]
  \EndFor

  \State Update $\theta$ with Adam (learning rate $\alpha$), using
  \[
    \nabla_\theta
    \frac{1}{|\mathcal B|}
    \sum_{(x,a,r,x')\in\mathcal B}
    \mathcal L_{\mathrm{ME}}(\theta;x,a,r,x')
  \]

  \If{$t\bmod C=0$}
    \State Update the target network
      $\bar\theta\gets(1-\tau)\bar\theta+\tau\theta$
  \EndIf
\EndFor
\end{algorithmic}
\end{algorithm}

\paragraph{$n$-step targets.}
The experiments of Section~\ref{sec:dmc-control} use $n$-step returns, which amounts to
replacing $r$ by the cumulative reward $R^{(n)}=\sum_{i=0}^{n-1}\gamma^{i}r_{t+i}$
and $\gamma$ by $\gamma^{n}$ in lines~7--9, the transition stored in $\mathcal M$
being $(x_t,a_t,R^{(n)},x_{t+n})$. On termination the bootstrap factor is set
to $0$, so that $\widehat\mu_k$ reduces to the moments of the Dirac at the
normalized terminal return.

\FloatBarrier
\section{Maximum Entropy Reconstruction Algorithm}
\label{app:maxent-algo}

We describe the numerical reconstruction procedure used in
Section~\ref{sec:max-entropy}. Given normalized power moments
$(1,\widetilde S_1,\ldots,\widetilde S_m)$, the reconstruction
wrapper first converts them to Chebyshev moments
$(c_0,c_1,\ldots,c_m)$ by a fixed polynomial change of basis.
Here $c_0=1$ is the normalization constraint; only
$c=(c_1,\ldots,c_m)^\top$ enters the optimization.

\paragraph{Primal and dual formulations.}
The continuous MaxEnt problem is
\begin{equation}
\label{eq:maxent-primal-app}
\begin{aligned}
\max_{p\geq0}\quad
&-\int_{-1}^{1}p(z)\log p(z)\,dz\\
\text{s.t.}\quad
&\int_{-1}^{1}p(z)\,dz=1,\qquad
\int_{-1}^{1}T_j(z)p(z)\,dz=c_j,
\quad j=1,\ldots,m.
\end{aligned}
\end{equation}
As in Section~\ref{sec:max-entropy}, we use the
exponential-family parameterization
\[
p_\lambda(z)
=
\frac{\exp\!\left(\sum_{j=1}^{m}\lambda_jT_j(z)\right)}
     {Z(\lambda)},
\qquad
Z(\lambda)
=
\int_{-1}^{1}
\exp\!\left(\sum_{j=1}^{m}\lambda_jT_j(z)\right)\,dz,
\]
and minimize the associated dual objective
\begin{equation}
\label{eq:maxent-dual-app}
\min_{\lambda\in\mathbb R^m}J(\lambda),
\qquad
J(\lambda)=\log Z(\lambda)-\lambda^\top c.
\end{equation}
Writing $T(z)=(T_1(z),\ldots,T_m(z))^\top$, its
gradient and Hessian are
\begin{equation}
\label{eq:maxent-grad-hess}
\nabla J(\lambda)=\mathbb E_{p_\lambda}[T]-c,
\qquad
\nabla^2J(\lambda)=\operatorname{Cov}_{p_\lambda}(T).
\end{equation}
Thus, the gradient is the moment residual, and the
positive-semidefinite Hessian gives convexity of $J$.

\paragraph{Gauss--Legendre discretization.}
We approximate the integrals in the dual objective using
an $N_q$-point Gauss--Legendre rule with nodes and weights
$\{(y_g,\omega_g)\}_{g=1}^{N_q}$.

\begin{algorithm}[H]
\caption{\textsc{GaussLegendreNodes}:
quadrature nodes and weights on $[-1,1]$}
\label{alg:gl}
\begin{algorithmic}
\Function{GaussLegendreNodes}{$N_q$}
  \State $(\hat y_1,\ldots,\hat y_{N_q}),
    (\hat\omega_1,\ldots,\hat\omega_{N_q})
    \gets$ roots and weights of the degree-$N_q$
    Legendre polynomial
  \State \Return
    $\{(y_g,\omega_g)\}_{g=1}^{N_q}
    \gets\{(\hat y_g,\hat\omega_g)\}_{g=1}^{N_q}$
\EndFunction
\end{algorithmic}
\end{algorithm}

\paragraph{Discretized dual and moment residual.}
Set $T_{jg}:=T_j(y_g)$ and
$u_g(\lambda):=\sum_{j=1}^{m}\lambda_jT_{jg}$.
Replacing the integrals by quadrature gives
\begin{equation}
\label{eq:maxent-discrete-dual}
J_{N_q}(\lambda)
=
\log\!\left(\sum_{g=1}^{N_q}
\omega_g e^{u_g(\lambda)}\right)-\lambda^\top c.
\end{equation}
For numerical evaluation, the implementation floors
quadrature weights at $10^{-300}$ before taking their
logarithms; the numerical expressions below use these
stabilized weights.
The normalized quadrature masses are
\begin{equation}
\label{eq:quad-masses}
p_{\lambda,g}
:=
\frac{\omega_g e^{u_g(\lambda)}}
     {\sum_{h=1}^{N_q}\omega_h e^{u_h(\lambda)}},
\qquad
\sum_{g=1}^{N_q}p_{\lambda,g}=1.
\end{equation}

With $\mathbf p_\lambda=(p_{\lambda,g})_{g=1}^{N_q}$,
$\omega=(\omega_g)_{g=1}^{N_q}$, and
$T\in\mathbb R^{m\times N_q}$, we have
\[
\mathbf p_\lambda
=\operatorname{softmax}(T^\top\lambda+\log\omega).
\]
Both the objective and masses are evaluated stably by
subtracting the largest entry of
$T^\top\lambda+\log\omega$ before exponentiation.
The discretized gradient and Hessian are
\begin{equation}
\label{eq:discrete-grad-hess}
\begin{aligned}
g(\lambda)&=T\mathbf p_\lambda-c,\\
H(\lambda)&=
T\operatorname{diag}(\mathbf p_\lambda)T^\top
-(T\mathbf p_\lambda)(T\mathbf p_\lambda)^\top.
\end{aligned}
\end{equation}

\paragraph{Damped Newton solver.}
Algorithm~\ref{alg:maxent-newton} applies damped Newton
steps to $J_{N_q}$ and stops when $\|g(\lambda)\|_2$
is below the prescribed tolerance.
For each direction $\Delta\lambda$, Armijo backtracking
tests $\alpha=1,1/2,\ldots,2^{-(B-1)}$ and accepts the
first trial with finite objective satisfying
\begin{equation}
\label{eq:maxent-armijo}
J_{N_q}(\lambda+\alpha\Delta\lambda)
\leq J_{N_q}(\lambda)
+10^{-4}\alpha\,g(\lambda)^\top\Delta\lambda.
\end{equation}
Each trial evaluates both
$J_{\mathrm{trial}}=J_{N_q}(\lambda_{\mathrm{trial}})$
and
$\mathbf p_{\mathrm{trial}}
=\mathbf p_{\lambda_{\mathrm{trial}}}$;
these values are retained on acceptance.
A failed linear solve or line search increases the damping
and triggers another attempt, with at most 60 attempts per
outer iteration. The iterate changes only after an accepted
step; if all attempts fail, the solver stops and reports
the final residual and convergence flag.

The solver defaults are $\varepsilon=10^{-6}$,
$K=50\,000$, $B=60$, $\rho_0=10^{-12}$, and
$\lambda_0=0$.
The reconstruction wrapper defaults to ordinary
Gauss--Legendre quadrature with $n_{\mathrm{quad}}=500$;
its quadrature mode, node budget, and tolerance can be
overridden by the caller.

\begin{algorithm}[H]
\caption{\textsc{MaxEntNewton}: damped Newton reconstruction}
\label{alg:maxent-newton}
\begin{algorithmic}[1]
\Require full Chebyshev moment vector $(1,c_1,\ldots,c_m)$,
  $m\geq1$, grid $\{(y_g,\omega_g)\}_{g=1}^{N_q}$
\Require tolerance $\varepsilon$, maximum iterations $K$,
  line-search budget $B$, initial damping $\rho_0$,
  initial parameter $\lambda_0$

\State $c\gets(c_1,\ldots,c_m)^\top$;
  $T_{jg}\gets T_j(y_g)$ for $j=1,\ldots,m$,
  $g=1,\ldots,N_q$
\State $\omega_g\gets\max\{\omega_g,10^{-300}\}$
  for $g=1,\ldots,N_q$
\State $\lambda\gets\lambda_0$, $\rho\gets\rho_0$,
  $k\gets0$
\State Evaluate $J_{\mathrm{cur}}\gets J_{N_q}(\lambda)$,
  $\mathbf p\gets\mathbf p_\lambda$;
  set $g\gets T\mathbf p-c$

\For{$k=1,\ldots,K$}
  \If{$\|g\|_2<\varepsilon$}
    \State \textbf{break}
  \EndIf

  \State $H\gets T\operatorname{diag}(\mathbf p)T^\top
    -(T\mathbf p)(T\mathbf p)^\top$
  \State $H\gets(H+H^\top)/2$;
    $\kappa\gets\max\{\operatorname{tr}(H)/m,10^{-300}\}$
  \State $\mathrm{accepted}\gets\mathrm{false}$

  \For{$s=1,\ldots,60$}
    \State Attempt to solve
      $(H+\rho\kappa I)\Delta\lambda=-g$
    \If{the linear solve succeeds}
      \State Run at most $B$ Armijo trials as in
        \eqref{eq:maxent-armijo}
      \If{a trial $\lambda_{\mathrm{trial}}$ is accepted}
        \State $\lambda\gets\lambda_{\mathrm{trial}}$,
          $J_{\mathrm{cur}}\gets J_{\mathrm{trial}}$,
          $\mathbf p\gets\mathbf p_{\mathrm{trial}}$
        \State $g\gets T\mathbf p-c$,
          $\rho\gets\max\{\rho/2,10^{-14}\}$
        \State $\mathrm{accepted}\gets\mathrm{true}$
        \State \textbf{break}
      \EndIf
    \EndIf
    \State $\rho\gets\max\{10\rho,10^{-14}\}$
  \EndFor

  \If{$\mathrm{accepted}=\mathrm{false}$}
    \State \textbf{break}
  \EndIf
\EndFor

\State $r_{\mathrm{res}}\gets\|T\mathbf p-c\|_2$,
  $\mathrm{converged}\gets(r_{\mathrm{res}}<\varepsilon)$
\State \Return $\mathbf p$, $(y_g)_{g=1}^{N_q}$,
  $\mathrm{converged}$, $r_{\mathrm{res}}$, $k$
\end{algorithmic}
\end{algorithm}

\paragraph{Output in return units.}
For a support interval with midpoint $\zeta$ and positive
half-width $d$, the wrapper maps the nodes to
$z_g=\zeta+d\,y_g$ and keeps their masses unchanged.
The resulting numerical representation is
$\sum_{g=1}^{N_q}p_{\lambda,g}\delta_{z_g}$.
The wrapper returns these nodes and masses together with
the solver diagnostics.
The reported residual and convergence flag concern the
discretized moment constraints, not quadrature accuracy.

\FloatBarrier

\end{document}

%% file: math_commands.tex
\usepackage{amsmath,amsfonts,bm}

\def\eqref#1{equation~\ref{#1}}

\def\1{\bm{1}}

\DeclareMathAlphabet{\mathsfit}{\encodingdefault}{\sfdefault}{m}{sl}
\SetMathAlphabet{\mathsfit}{bold}{\encodingdefault}{\sfdefault}{bx}{n}

\newcommand{\E}{\mathbb{E}}

\DeclareMathOperator*{\argmax}{arg\,max}
\DeclareMathOperator*{\argmin}{arg\,min}